\documentclass{article} 
\usepackage{iclr2027_conference,times}

\usepackage{amsmath,amsfonts,bm}

\def\eqref#1{equation~\ref{#1}}

\def\1{\bm{1}}

\DeclareMathAlphabet{\mathsfit}{\encodingdefault}{\sfdefault}{m}{sl}
\SetMathAlphabet{\mathsfit}{bold}{\encodingdefault}{\sfdefault}{bx}{n}

\usepackage{hyperref}
\usepackage{url}

\title{Omni-CoWork: From Collaborative Audio-Visual Discussions to Workspace Edits}

\author{%
Hongcheng Liu$^{1,2}$\thanks{\,Equal contribution.\quad
$^{\dagger}$\,Work done during internship at Alibaba Group.\quad
$^{\ddagger}$\,Corresponding authors.}\kern0.45em\footnotemark[2]\kern0.45em\quad
Donghua Cai$^{2,3}$\footnotemark[1]\kern0.45em\footnotemark[2]\kern0.45em\quad
Yuxin Liu$^{2,4}$\footnotemark[1]\kern0.45em\footnotemark[2]\kern0.45em\quad
Yunfei Chu$^{2}$\footnotemark[3]\kern0.45em\quad Xun Gong$^{2}$\\[2pt]
\textbf{Yiheng Chen$^{2,1}$\footnotemark[2]\kern0.45em\quad
Yuhao Wang$^{1}$\quad Yusheng Liao$^{1}$\quad
Qize Yang$^{2}$\quad Jin Xu$^{2}$\quad Yu Wang$^{1}$\footnotemark[3]\kern0.45em}\\[5pt]
$^{1}$Shanghai Jiao Tong University\qquad $^{2}$Alibaba Token Hub, Alibaba Group\\
$^{3}$Tsinghua University\qquad $^{4}$University of Science and Technology of China%
}

\usepackage{graphicx} 
\usepackage{tabularx}
\usepackage{booktabs}
\usepackage{multirow}

\usepackage{booktabs,tabularx}
\usepackage[table]{xcolor}

\usepackage{wrapfig}
\usepackage{capt-of}
\usepackage[caption=false]{subfig}
\usepackage{needspace}
\usepackage{placeins}
\usepackage{float}

\definecolor{taxonomyblue}{HTML}{36566F}
\definecolor{taxonomyshade}{HTML}{EDF2F6}

\usepackage{tcolorbox}

\tcbuselibrary{breakable}

\newtcolorbox[auto counter,number within=section]{apppromptbox}[2][]{%
    breakable,
    colback=black!3,
    colframe=black!20,
    colbacktitle=black!7,
    coltitle=black,
    boxrule=0.4pt,
    arc=1mm,
    left=8pt,
    right=8pt,
    top=6pt,
    bottom=6pt,
    before skip=10pt,
    after skip=10pt,
    fonttitle=\small\bfseries,
    fontupper=\small,
    title={Prompt \thetcbcounter.\ #2},
    title after break={Prompt \thetcbcounter.\ #2 (continued)},
    lines before break=5,
    before upper={%
        \setlength{\parindent}{0pt}%
        \setlength{\parskip}{4pt}%
    },
    #1
}

\newcommand{\finding}[2]{%
\begin{tcolorbox}[
    colback=black!3,
    colframe=black!20,
    boxrule=0.4pt,
    arc=1mm,
    boxsep=0pt,
    left=8pt,
    right=8pt,
    top=3.5pt,
    bottom=3.5pt,
    before skip=5pt,
    after skip=5pt
]
\normalsize
\textbf{Finding #1.} #2
\end{tcolorbox}%
}

\iclrfinalcopy
\begin{document}

\maketitle
\begin{abstract}
Large language model (LLM) agents can substantially support collaborative work by assisting with coding, document editing, and content creation. However, when teams discuss changes around shared artifacts, users must still consolidate their evolving decisions into explicit instructions before delegating edits to agents, adding effort and delaying execution. This raises a key question: can agents infer and implement a group's final decisions directly from audio-visual discussions into workspace edits? To explore it, we introduce \textbf{Omni-CoWork}, a benchmark for translating collaborative audio-visual discussions into verifiable workspace edits. It contains 124 tasks with human-recorded views and 1,213 synthetic tasks, with executable checks assessing both required changes and preservation constraints. Across seven agents, task success reaches at most 4.0\% and 24.3\% on the two splits, respectively, whereas substantial gains with gold instructions point to intent understanding as a major bottleneck. Investigating this bottleneck, we find that richer audio-visual descriptions alone remain insufficient: task success improves when agents ground discussion references in artifacts and revisit evidence during execution. These findings highlight the need for \emph{grounded collective reasoning}: recovering final collective decisions, grounding them in artifacts, and verifying their realization as the workspace evolves. We translate these requirements into an Omni-CoWork skill that yields consistent gains on two agents but leaves most tasks unsolved, underscoring the need for more effective methods to bridge the gap to reliable practical use.
\end{abstract}

\section{Introduction}
\label{sec:intro}

Large language model (LLM) agents increasingly support coding~\citep{wang2025openhands}, document editing~\citep{zhang2025ufo}, and content creation~\citep{zheng2025pptagent}, but still rely on explicit user instructions~\citep{ma2025requirements}. In collaborative work, however, requirements often emerge through discussions around shared artifacts~\citep{ju2025collaborating}. Users must therefore translate evolving decisions into explicit requests specifying what to change and what to preserve before agents can act, adding manual effort and delaying execution.

Removing this manual step requires more than transcription: agents must distinguish final decisions from discarded proposals~\citep{silva2026gadr} and ground discussion references in editable artifacts~\citep{wang2025overhearing}, while identifying what must remain unchanged. This ability to recover actionable intent is not directly tested by benchmarks such as SWE-bench Pro and TheAgentCompany, which begin with explicit task descriptions~\citep{deng2026swebenchpro,xu2025theagentcompany} and thus bypass requirement recovery. This raises a key question: \textit{can agents infer and implement a group's final decisions directly from collaborative audio-visual discussions into workspace edits?}

\begin{figure*}[t]
\centering
\includegraphics[width=0.95\linewidth]{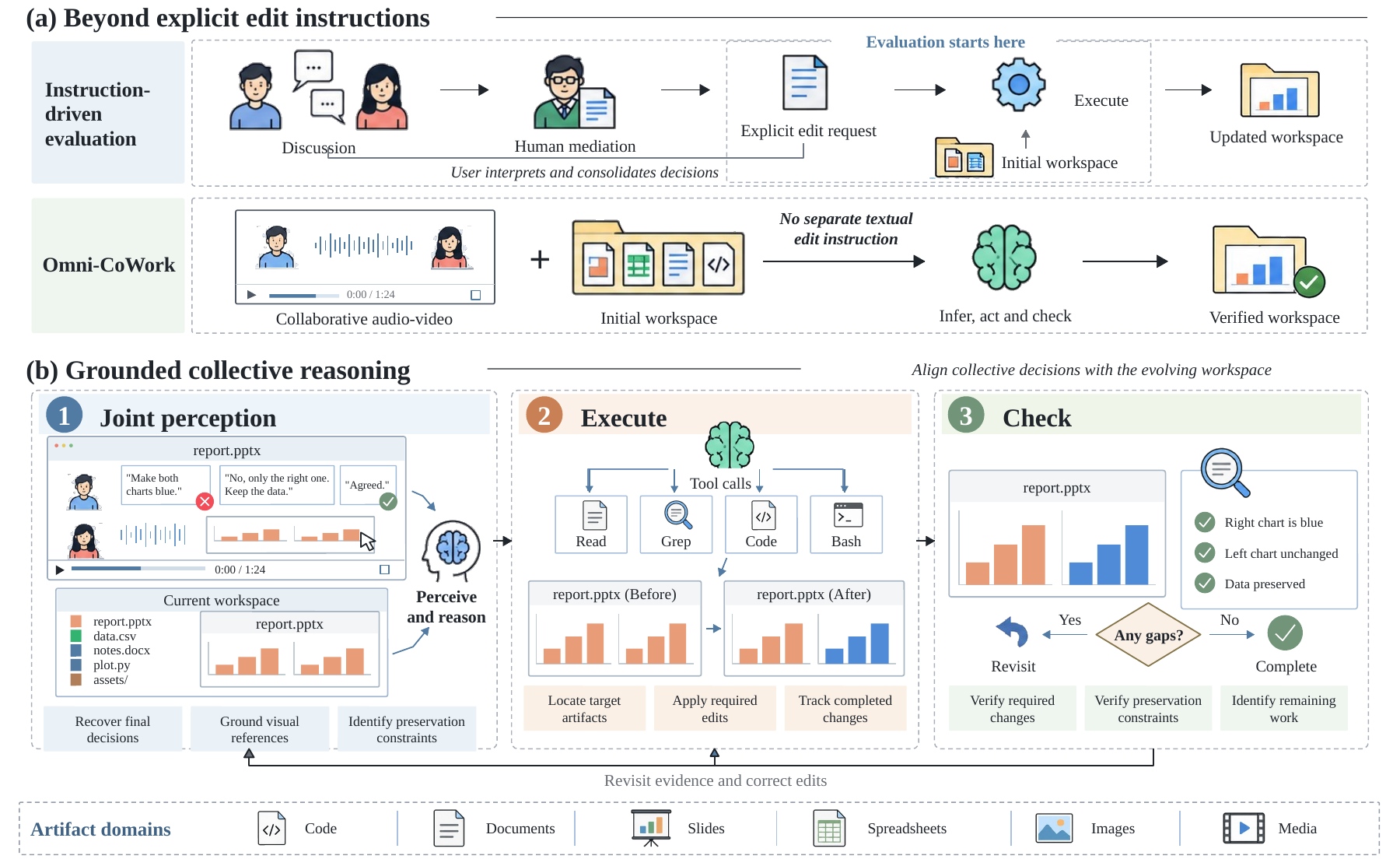}
\caption{Overview of Omni-CoWork. (a) Agents infer and implement edits from collaborative audio-visual discussions and an initial workspace, without explicit edit instructions. (b) Agents recover and ground decisions, execute edits, and verify required changes and preservation constraints.}
\label{fig:benchmark_overview}
\end{figure*}

To investigate this question, we introduce \textbf{Omni-CoWork}, a benchmark for translating audio-visual discussions into workspace edits. Each task provides an initial workspace and a discussion recording, requiring the agent to infer and implement the final decisions without a separate textual edit specification. We instantiate this setting in 124 human-recorded and 1,213 synthetic tasks spanning code, documents, slides, spreadsheets, images, and media, with controlled variation in discussion complexity and editing requirements. Since correct execution must respect both what to change and what to preserve, we evaluate final workspaces using executable property checks, allowing multiple valid implementations rather than requiring an exact match to a reference workspace.

Across seven agents, task success reaches at most 4.0\% on human-recorded tasks and 24.3\% on synthetic tasks. Giving Claude gold instructions substantially improves success with the same executor, identifying intent understanding as a major bottleneck. We therefore examine how agents use discussion evidence, finding that visual and spoken inputs are complementary but that richer descriptions alone remain insufficient for reliable task completion. Beyond perceptual detail, agents benefit from grounding references in the workspace and revisiting them during execution, yet struggle to recognize incorrect implementations. Recovering a decision thus does not ensure that an agent can verify whether it has been correctly carried out.

Taken together, these findings motivate \emph{grounded collective reasoning}: recovering the group's final decisions, grounding them in specific artifacts, and verifying their realization as the workspace evolves. To probe how far explicit guidance can address these requirements, we distill them into an Omni-CoWork skill and evaluate it on two agents. The skill improves task success on both splits, but most tasks remain unsolved, leaving a substantial gap to reliable practical use and motivating more effective methods for grounded collective reasoning.

Our contributions are threefold:
\begin{itemize}
    \item We introduce Omni-CoWork, a benchmark for translating audio-visual discussions into workspace edits, with executable checks of required changes and preservation constraints.

    \item We evaluate seven agents, identifying intent understanding as a major bottleneck and diagnosing the roles of multimodal evidence, artifact grounding, and execution verification.

    \item We frame \emph{grounded collective reasoning} as a research challenge and distill a skill, finding consistent gains but a substantial remaining gap to reliable practical use.
\end{itemize}

\section{Related Work}
\label{sec:related_works}

\subsection{Workspace Agents and Collaboration}
\label{sec:related_cowork}

Agent benchmarks commonly evaluate execution from explicit task descriptions~\citep{liu2024agentbench}. SWE-bench~\citep{jimenez2024swebench} tests repository-level issue resolution, while WebArena~\citep{zhou2024webarena}, OSWorld~\citep{xie2024osworld}, and WorkArena~\citep{drouin2024workarena} cover web, desktop, and enterprise workflows. Human--AI collaboration research studies interactive writing in CoAuthor~\citep{lee2022coauthor} and shared task environments in Collaborative Gym~\citep{shao2026collaborativegym}. Omni-CoWork focuses on the step between discussion and execution: recovering the group's final decisions before acting. Its requirements are conveyed through an audio-visual discussion rather than a separate edit specification, so agents must distinguish accepted changes from discarded proposals and ground them in the workspace.

\subsection{Audio-Visual Benchmarks}
\label{sec:related_omni}

OmniVideoBench~\citep{li2026omnivideobench}, WorldSense~\citep{hong2026worldsense}, and Daily-Omni~\citep{zhou2026dailyomni} assess audio-visual understanding through question answering. Other benchmarks target cross-modal hallucination~\citep{kim2025avhbench}, event captioning, and temporal grounding~\citep{geng2025longvale}. Their outputs describe or interpret recordings. Omni-CoWork instead evaluates the resulting workspace: understanding must lead to correct edits while preserving protected content. This outcome-based evaluation connects audio-visual interpretation to artifact grounding, execution, and verification, rather than treating perception as the final objective.

\section{Omni-CoWork Benchmark}
\label{sec:benchmark}

\subsection{Task Formulation}
\label{sec:task_formulation}

As illustrated by the example in Figure~\ref{fig:benchmark_overview}, the agent receives a collaborative audio-visual recording and an initial workspace, and must infer and implement the group's final decisions without a separate textual edit specification. To determine both what was finally agreed and where it applies, the agent may revisit the recording, read and render artifacts, and edit files through multi-round tool interactions. The reference solution and verifier remain hidden throughout this process.

Task success requires the final workspace to satisfy both the required changes and preservation constraints specified by the group's final decisions. We assess these requirements with executable property checks, allowing valid implementations to differ from the reference workspace.

\subsection{Data Construction}
\label{sec:data_construction}

\begin{figure*}[t]
\centering
    \includegraphics[width=0.95\linewidth]{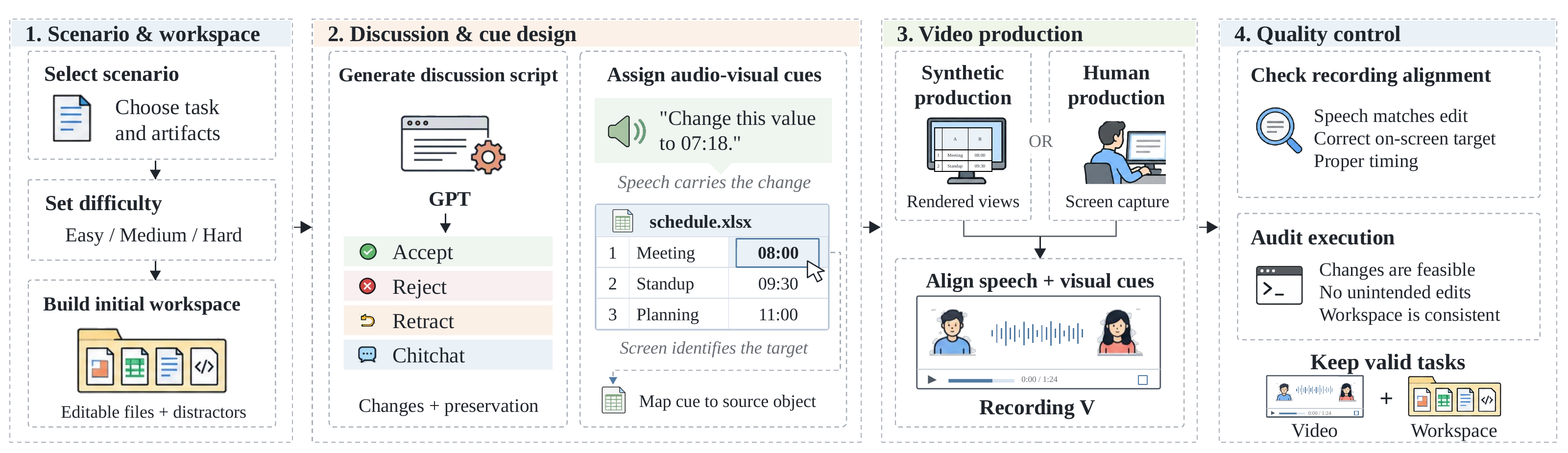}
\caption{Omni-CoWork construction: (1) create workspaces, (2) script decisions and visual cues, (3) produce synthetic or human-recorded views, and (4) validate alignment and executability. Only the recording and initial workspace are agent-visible.}
\label{fig:data_pipeline}
\end{figure*}

We construct each task from the workspace outward: create editable files, script a discussion about them, assign speech and visual cues, and produce the recording. The group's final decisions define both the reference solution and executable checks. As Figure~\ref{fig:data_pipeline} illustrates, this shared specification aligns the recording, editable artifacts, and evaluation criteria.

\subsubsection{Scenario and Workspace Construction}
\label{sec:workspace_establishment}

\FloatBarrier
\begin{table}[t]
\centering
\small
\setlength{\tabcolsep}{5pt}
\renewcommand{\arraystretch}{1.0}

\caption{Artifact families and discussion item types in Omni-CoWork. Appendix~\ref{app:dataset_details} provides details.}
\label{tab:task_taxonomy}

\begin{tabularx}{\linewidth}{
    @{}
    >{\raggedright\arraybackslash}p{0.15\linewidth}
    >{\raggedright\arraybackslash}p{0.30\linewidth}
    >{\raggedright\arraybackslash}X
    @{}
}
\toprule

\rowcolor{taxonomyshade}
\multicolumn{3}{c}{
    \strut\textcolor{black}{\textbf{ Artifact families}}
} \\
\textbf{Family} & \textbf{Types} & \textbf{Representative operations} \\
\midrule

Structured data & CSV, JSON, YAML, INI, ENV
    & Update, add, remove, normalize entries \\
Documents & Markdown, minutes
    & Revise text and structure; record decisions \\
Code & Python
    & Modify logic, insert guards, replace blocks \\
Web pages & HTML (CSS, JS)
    & Edit DOM elements, attributes, styles, and animations \\
Office files & DOCX, PPTX, XLSX
    & Edit text, slides, tables, formulas, and charts \\
Images & PNG
    & Adjust appearance, crop regions \\
Audio/video & MP4, M4A
    & Trim, concatenate, retime, edit audio and subtitles \\


\rowcolor{taxonomyshade}
\multicolumn{3}{c}{
    \strut\textcolor{black}{\textbf{Discussion item types}}
} \\
\textbf{Type} & \textbf{Status} & \textbf{Required behavior} \\
\midrule

\textsc{Accept} & Accepted
    & Apply the edit \\
\textsc{Reject} & Rejected
    & Do not apply the proposal \\
\textsc{Retract} & Withdrawn
    & Do not apply the withdrawn proposal \\
\textsc{Chitchat} & Non-task
    & No edit required \\

\bottomrule
\end{tabularx}
\end{table}

Each scenario specifies artifact families and feasible operations, while a separate difficulty profile controls speaker count, discussion length, edit count, and distractor content. Table~\ref{tab:task_taxonomy} summarizes the artifact families, representative operations, and discussion item types. Based on these specifications, we instantiate an initial workspace with editable artifacts and distractor files, supporting either single-artifact tasks or coordinated changes across files. Creating the workspace first ensures that subsequent discussion references point to concrete, editable content.

\subsubsection{Discussion and Cue Design}
\label{sec:discussion_design}

Building on the initial workspace, we script discussions with accepted, rejected, and withdrawn proposals alongside non-task dialogue, corresponding respectively to the \textsc{Accept}, \textsc{Reject}, \textsc{Retract}, and \textsc{Chitchat} types in Table~\ref{tab:task_taxonomy}. Each proposal specifies a target and an intended modification, while final decisions determine which changes to apply and what to preserve. These decisions in turn define the reference workspace and the editing and preservation checks.

We then ground the scripted discussion in the workspace by linking each visual cue to its source object, such as a cell, text block, slide element, or media interval. For edits requiring both modalities, speech expresses the change while pointing or selection identifies the target; for example, ``change this value to 07:18'' accompanies a highlighted cell without naming its address.

\subsubsection{Video Production}
\label{sec:video_recording}

We combine synthetic rendering for scalable construction with human-operated screen recording for real application interfaces. In both pipelines, GPT-5.5~\citep{openai2026gpt55} generates scripted Chinese dialogue and Seed-TTS-2.0~\citep{byteplus2026seedtts2} synthesizes multi-speaker speech, as detailed in Appendix~\ref{app:rendering_speech}. Synthetic videos are generated using renderers, while human-recorded videos are captured by doctoral students operating real applications.

\subsubsection{Quality Control}
\label{sec:quality_control}

We validate that the recording, workspace, and verifier consistently reflect the group's final decisions. Recording checks confirm that decisions are conveyed, visual cues identify the correct targets at the relevant moments, and private construction metadata is absent. We then require the reference solution to pass all checks and the initial workspace to fail required-change checks. Properties already satisfied initially are treated as preservation constraints, preventing unchanged content from counting as completed edits.

To further assess executability, we provide an agent with gold instructions specifying accepted edits and their locations. When execution fails, we inspect the instructions, workspace, verifier, and execution trace to determine whether it stems from a model error or a task defect. We then make targeted corrections to defective tasks or remove them.

\subsection{Dataset Statistics}
\label{sec:dataset_statistics}
The benchmark comprises 1{,}337 task instances across the seven artifact categories summarized in Table~\ref{tab:task_taxonomy}, including 124 human-recorded tasks and 1{,}213 synthetic tasks. The synthetic split spans six difficulty tiers, with shared concepts supporting comparisons across tiers. As shown in Table~\ref{tab:scale}, synthetic tasks expand coverage from 7 to 15 file types and from 13 to 20 edit operations relative to the human-recorded split. Additional statistics on task composition, discussion duration, and accepted-change counts are provided in Appendix~\ref{app:difficulty}.

\begin{table*}[t]
\centering
\small
\setlength{\tabcolsep}{4pt}
\renewcommand{\arraystretch}{1.0}
\caption{Dataset scale and coverage. Items include accepted, rejected, and withdrawn proposals and non-task dialogue. Detailed composition is in Appendix~\ref{app:dataset_details}.}
\label{tab:scale}
\begin{tabular*}{\textwidth}{@{\extracolsep{\fill}}lrrrrrrrr@{}}
\toprule
 & \multicolumn{3}{c}{\textbf{Total}}
 & \multicolumn{2}{c}{\textbf{Per task (avg.)}}
 & \multicolumn{3}{c}{\textbf{Coverage diversity}} \\
\cmidrule(lr){2-4}
\cmidrule(lr){5-6}
\cmidrule(l){7-9}
Dataset
 & Tasks & Items & Video (h)
 & Items & Time (min)
 & Speakers (range) & File types & Op.\ types \\
\midrule
Human-recorded
 & 124 & 3{,}370 & 35.6
 & 27.2 & 17.2
 & 3--6 & 7 & 13 \\
Synthetic
 & 1{,}213 & 11{,}964 & 189.2
 & 9.9 & 9.4
 & 2--6 & 15 & 20 \\
\bottomrule
\end{tabular*}
\end{table*}

\subsection{Evaluation Metrics}
\label{sec:evaluation_metrics}
Our primary metric, \emph{Task success}, is the fraction of tasks whose final workspaces pass all required-change and preservation checks. To complement this all-or-nothing assessment, we also report \emph{E-Rate} and \emph{P-Rate}, the fractions of required edits and preservation constraints satisfied, respectively. An edit or constraint is satisfied only if all associated checks pass. We average these component rates across tasks with equal weight, excluding tasks without preservation constraints from P-Rate. Together, these metrics distinguish incomplete editing from damage to protected content, but neither alone captures whether a task has been completed successfully.




\section{Experimental Results}
\label{sec:results}

\subsection{Models and Environment}
\label{sec:models_and_tools}

\paragraph{Model coverage.}
We evaluate the seven agents listed in Table~\ref{tab:main_result}: five LLM-based agents and two Omni-based agents with native audio-visual perception. This coverage allows comparison of complete agent configurations for decision recovery, artifact grounding, and edit execution.

\paragraph{Agent framework.}
We implement our evaluation agents using \texttt{Qwen-Agent} to manage model--tool interactions. The framework connects the evaluated models to the workspace operations and audio-visual tools described below.
Each task runs in a separate sandbox initialized with the workspace and recording. The shared initial prompt provides workspace and recording paths and a file inventory, without preloaded media, accepted changes, or target locations.

\paragraph{Tool setup.}
All models operate in a shared tool-enabled workspace environment. The tool suite includes \texttt{Bash}, \texttt{code}, \texttt{Edit}, \texttt{Glob}, \texttt{Grep}, \texttt{Read}, and \texttt{Write} for workspace operations.
Audio-visual evidence is accessed through two tools. \texttt{read\_media}, available only to Omni-based agents, places multimedia content directly in the evaluated model's context. \texttt{omni\_av\_tool}, available to all agents, uses a fixed auxiliary Gemini-3.5-Flash model to answer questions about the recording in text. LLM-based agents therefore obtain recording evidence through this auxiliary model rather than perceiving it directly. Appendix~\ref{app:experimental_details} details the tool interfaces and standard evaluation protocol.

\paragraph{Experimental setup.}
In the standard evaluation, agents have up to 100 turns per task, with a maximum of 16{,}000 tokens per generation. A run ends when the agent stops or reaches the turn limit, after which executable verifiers score the final workspace without an LLM judge. To diagnose the role of intent understanding, we additionally evaluate Claude with gold instructions specifying accepted edits and target locations, while keeping the executor unchanged.

\begin{table}[!t]
\centering
\caption{Agent performance (\%). Task success requires all checks to pass; E-Rate and P-Rate measure required-change completion and preservation. \textcolor{black}{$^{*}$Human-agent results use 120 sampled synthetic tasks (approximately 10\% of the synthetic split).}}
\label{tab:main_result}
\small
\setlength{\tabcolsep}{3pt}
\renewcommand{\arraystretch}{1.0}
\begin{tabular*}{\textwidth}{@{\extracolsep{\fill}}lcccccc@{}}
\toprule
\multirow{2}{*}[-6pt]{Model} & \multicolumn{3}{c}{Human-Recorded} & \multicolumn{3}{c}{Synthetic} \\
\cmidrule(lr){2-4} \cmidrule(lr){5-7}
 & \shortstack{Task\\success$\uparrow$} & E-Rate$\uparrow$ & P-Rate$\uparrow$ & \shortstack{Task\\success$\uparrow$} & E-Rate$\uparrow$ & P-Rate$\uparrow$ \\
\midrule
\textcolor{black}{Human agent}
 & \textcolor{black}{87.9} & \textcolor{black}{96.8} & \textcolor{black}{99.6} & \textcolor{black}{92.5$^{*}$} & \textcolor{black}{97.5$^{*}$} & \textcolor{black}{99.5$^{*}$} \\
\midrule
\multicolumn{7}{c}{\textbf{LLM-based agents}} \\
\cmidrule(lr){1-7}
Claude Opus 4.8~\citep{anthropic2026opus48}
 & 0.0 & 43.3 & 97.2 & 19.4 & 54.5 & 94.1 \\
DeepSeek V4 Pro~\citep{deepseek2026v4}
 & 4.0 & 25.8 & 98.4 & 18.1 & 49.9 & 92.0 \\
Grok 4.6~\citep{xai2026grok46}
 & 4.0 & 36.0 & 97.9 & 16.8 & 47.7 & 94.7 \\
Qwen3.7 Max~\citep{qwen2026qwen37}
 & 0.0 & 25.3 & 89.8 & 8.2 & 33.6 & 87.3 \\
Kimi K3~\citep{kimi2026k3}
 & 1.6 & 14.4 & 95.2 & 9.7 & 33.9 & 94.9 \\
\midrule
\multicolumn{7}{c}{\textbf{Omni-based agents}} \\
\cmidrule(lr){1-7}
Gemini 3.8 Flash~\citep{google2026gemini38flash}
 & 4.0 & 53.0 & 93.1 & 24.3 & 60.1 & 94.3 \\
Seed 2.1 Pro~\citep{bytedance2026seed21}
 & 1.6 & 28.2 & 98.2 & 21.3 & 50.3 & 95.3 \\
\midrule
\multicolumn{7}{c}{\textbf{Gold-instruction reference}} \\
\cmidrule(lr){1-7}
Opus 4.8 + Gold Instructions
 & 61.3 & 94.0 & 99.6 & 56.8 & 83.9 & 98.3 \\
\bottomrule
\end{tabular*}
\end{table}

\begin{figure}[!t]
    \centering
    \setlength{\parskip}{0pt}
    \includegraphics[width=0.48\linewidth]{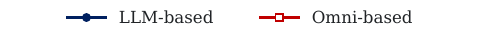}\par\vspace{2pt}
    \captionsetup[subfloat]{position=bottom,font=footnotesize,labelformat=parens,skip=0pt}
    \subfloat[Intent load\label{fig:synthetic_accepted_changes}]{%
        \includegraphics[width=0.24\linewidth]{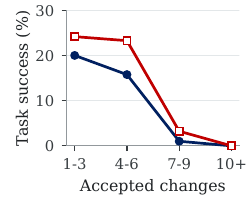}}\hfill
    \subfloat[Files involved\label{fig:synthetic_workspace_files}]{%
        \includegraphics[width=0.24\linewidth]{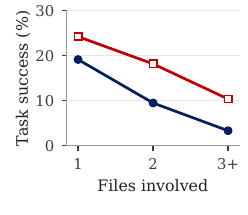}}\hfill
    \subfloat[Decision dynamics\label{fig:synthetic_discussion_dynamics}]{%
        \includegraphics[width=0.24\linewidth]{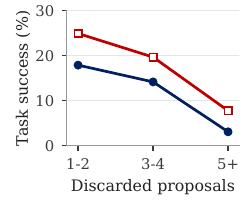}}\hfill
    \subfloat[Task complexity\label{fig:synthetic_task_complexity}]{%
        \includegraphics[width=0.24\linewidth]{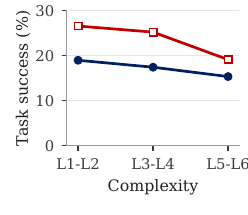}}
    \caption{Task success on synthetic tasks. Discarded proposals are rejected or withdrawn. Complexity bands average adjacent presets from Table~\ref{tab:app_difficulty}.}
    \label{fig:synthetic_breakdown}
\end{figure}

\subsection{Main Results}

Table~\ref{tab:main_result} shows that connecting an LLM executor to an Omni perception tool is far from sufficient for reliable collaborative editing. Despite access to audio-visual evidence and workspace operations, the five LLM-based agents achieve at most 4.0\% task success on human-recorded tasks and 19.4\% on synthetic tasks. The challenge is not confined to this configuration: even with native audio-visual perception, the best synthetic success reaches only 24.3\%, while the human-recorded maximum remains 4.0\%. These low success rates indicate a substantial gap between accessing multimodal evidence and reliably carrying out the group's intended changes.

Partial progress does not resolve this difficulty. On human-recorded tasks, Claude attains a 43.3\% E-Rate and a 97.2\% P-Rate but solves no task fully. Completing some edits and preserving most protected content thus falls short of satisfying the group's decisions and preservation constraints together. These results establish collaborative editing as a challenging task for current agents and motivate further analysis of its bottlenecks.

\subsection{Performance Breakdown}
\label{sec:performance_breakdown}

\paragraph{Intent understanding is a major bottleneck.}
Table~\ref{tab:main_result} shows that gold instructions raise Claude's task success from 0.0\% to 61.3\% on human-recorded tasks and from 19.4\% to 56.8\% on synthetic tasks with the same executor. This gap points to intent understanding as a major bottleneck: recovering final decisions, resolving their targets, and translating them into actionable requirements. The remaining failures also reveal substantial execution difficulty even with explicit requirements.

\paragraph{Intent load and cross-file scope.}
Consistent with this diagnosis, Figure~\ref{fig:synthetic_accepted_changes} shows that, as accepted changes increase from 1--3 to 7--9, task success drops from 20.1\% to 1.0\% for LLM-based agents and from 24.3\% to 3.3\% for Omni-based agents, reaching 0.0\% for both at 10+. This decline suggests a growing burden of understanding and tracking the group's intended changes. For cross-file grounding, Figure~\ref{fig:synthetic_workspace_files} shows that success falls from 19.2\% to 3.4\% and from 24.3\% to 10.4\%, respectively, as the number of files involved increases from one to three or more. This trend suggests greater difficulty in matching decisions to the correct artifacts and coordinating the intended edits across files. Although the all-checks criterion also becomes harder to satisfy as changes accumulate, these trends highlight a central challenge of intent understanding and grounding: determining what the group wants changed and in which file.

\paragraph{Decision dynamics and task complexity.}
Beyond intent load and file scope, Figure~\ref{fig:synthetic_discussion_dynamics} shows that, as discarded proposals increase from 1--2 to 5+, task success drops from 17.9\% to 3.1\% for LLM-based agents and from 25.0\% to 7.8\% for Omni-based agents. More rejected or withdrawn proposals make it harder to distinguish final requirements from discarded alternatives. At the broader task level, Figure~\ref{fig:synthetic_task_complexity} shows that success falls from 19.0\% to 15.4\% and from 26.6\% to 19.2\%, respectively, from L1--L2 to L5--L6. As Table~\ref{tab:app_difficulty} shows, higher presets increase recording length, speaker count, and distractor files, while mean accepted-change counts remain within 4.6--4.9. This requires integrating evidence across speakers and time while locating relevant artifacts. Together, these trends reinforce the difficulty of recovering final intent and grounding it in the correct files.

\section{Further Analysis}
\label{sec:further_analysis}

The preceding results reveal a substantial gap between executing explicit instructions and recovering intended edits from collaborative discussions. To understand the challenges underlying this gap, we investigate how agents integrate audio-visual evidence, ground collective decisions in workspace artifacts, and verify their realization during execution. We evaluate Claude-Opus-4.8 (Claude) and Gemini-3.8-Flash (Gemini) on 268 synthetic tasks previously solved fully by Claude with gold instructions, selecting tasks with demonstrated executability to reduce execution-related confounding.

\begin{table}[H]
    \captionsetup{position=top}
    \caption{Perceptual access and evidence richness (\%). (a) Task success (T-Rate), E-Rate, and P-Rate with upfront evidence. (b) Task success with agent-retrieved evidence. Gold-instruction scores in (b) are obtained from a separate evaluation on the selected analysis tasks.}
    \label{tab:perceptual_ablations}
    \centering
    \begingroup
    \footnotesize
    \setlength{\tabcolsep}{3pt}
    \renewcommand{\arraystretch}{1.0}
    \captionsetup[subfloat]{position=top,font=small,labelformat=parens,skip=3pt}
    \subfloat[Input modality\label{tab:perceptual_modality}]{%
    \begin{minipage}[t]{0.53\linewidth}
        \centering
        \setlength{\tabcolsep}{2pt}
        \begin{tabular*}{\linewidth}{@{\extracolsep{\fill}}lcccccc@{}}
            \toprule
            \multirow{2}{*}{Input} & \multicolumn{3}{c}{Claude} & \multicolumn{3}{c}{Gemini} \\
            \cmidrule(lr){2-4}\cmidrule(l){5-7}
            & \shortstack{T-Rate} & E-Rate & P-Rate
            & \shortstack{T-Rate} & E-Rate & P-Rate \\
            \midrule
            Vision & 2.6 & 14.2 & 98.2 & 2.2 & 9.1 & 99.0 \\
            Audio & 6.0 & 33.1 & 95.3 & 0.7 & 2.8 & 96.6 \\
            AV & 32.1 & 65.3 & 98.9 & 25.0 & 52.1 & 97.5 \\
            \bottomrule
        \end{tabular*}
    \end{minipage}}\hfill
    \subfloat[Task success $\uparrow$\label{tab:perceptual_evidence}]{%
    \begin{minipage}[t]{0.44\linewidth}
        \centering
        \begin{tabular*}{\linewidth}{@{\extracolsep{\fill}}lcc@{}}
            \toprule
            \shortstack{Evidence setting} & Claude & Gemini \\
            \midrule
            Frames & 4.9 & 4.1 \\
            Frames + transcript & 33.6 & 23.1 \\
            Frames + annotations & 34.3 & 31.7 \\
            \cmidrule{1-3}
            Gold Instructions & 96.3 & 90.3 \\
            \bottomrule
        \end{tabular*}
    \end{minipage}}
    \endgroup
\end{table}

\subsection{RQ1: Are Visual and Spoken Evidence Complementary?}
\label{sec:analysis_modality}

Evidence about intended edits can be distributed across spoken discussion and visual context. We therefore compare \textsc{Vision}, \textsc{Audio}, and \textsc{Audio-Visual} inputs to assess their individual and joint contributions to intent recovery. The selected evidence is supplied upfront, rather than retrieved on demand, to reduce information loss from incomplete agent-driven inspection of the recording. Across conditions, agents retain workspace access but cannot access unselected channels.

Table~\ref{tab:perceptual_modality} shows that joint input raises task success to 32.1\% for Claude and 25.0\% for Gemini, compared with 0.7--6.0\% across single-channel conditions. E-Rate also rises to 65.3\% and 52.1\%, while P-Rate stays high across all conditions. These results suggest that recovering intended edits requires integrating spoken decisions with visual context, since either modality alone provides incomplete evidence. Yet most tasks remain unsolved with joint input, motivating further investigation into whether richer audio-visual evidence can improve intent understanding.

\finding{1}{Visual and spoken evidence complement each other, improving task success and required-change completion, but joint access alone remains insufficient.}

\subsection{RQ2: Is Richer Audio-Visual Evidence Sufficient?}
\label{sec:analysis_perception}

We next examine whether more explicit discussion evidence improves task completion. Agents retain the same workspace tools and retrieve evidence on demand: frames, frames with transcripts, or frames with structured discussion annotations that include speaker information and decision status. Table~\ref{tab:perceptual_evidence} shows that adding transcripts raises task success from 4.9\% to 33.6\% for Claude and from 4.1\% to 23.1\% for Gemini. Replacing transcripts with annotations provides a further 0.7 and 8.6 percentage points, reaching 34.3\% and 31.7\%, respectively. Despite these improvements, both agents remain far below their gold-instruction performance of 96.3\% and 90.3\%. These results suggest that simply enriching audio-visual descriptions does not bridge the gap between discussion evidence and actionable workspace edits.

\finding{2}{Richer audio-visual descriptions improve task success, but greater perceptual detail alone remains insufficient for reliable completion, motivating stronger grounding of discussion decisions in workspace artifacts.}

\subsection{RQ3: Does Joint AV--Workspace Perception Improve Grounding?}
\label{sec:analysis_grounding}

Richer descriptions still require grounding in concrete artifacts, prompting us to test joint perception of the recording and workspace. To isolate the effect of perceptual input, we use a fixed auxiliary perceiver, Gemini-3.5-Flash, to generate a single plan from the recording, workspace, or both. Claude and Gemini then execute the plan with the same workspace access and tools across conditions, without recording access or further perception calls. This separates the effect of the perceiver's input from differences in workspace access or repeated consultation during execution.

\noindent
\begin{minipage}[t]{0.57\linewidth}
\vspace{0pt}
Figure~\ref{fig:joint_grounding_ablation} shows that joint input raises success from 20.9\% to 31.0\% for Claude and from 19.0\% to 29.1\% for Gemini relative to recording-only plans, a gain of 10.1 percentage points for each. Workspace-only plans achieve 0.0\% for both. Thus, discussion evidence and workspace context play complementary roles: the former conveys the group's intended changes, while the latter helps connect them to concrete editing targets. Joint perception thus improves task completion under fixed-plan execution, highlighting the value of connecting collective decisions to artifacts during planning.
\end{minipage}\hfill
\begin{minipage}[t]{0.40\linewidth}
\vspace{0pt}
\centering
\setlength{\parskip}{0pt}
\setlength{\belowcaptionskip}{0pt}
\includegraphics[width=0.95\linewidth]{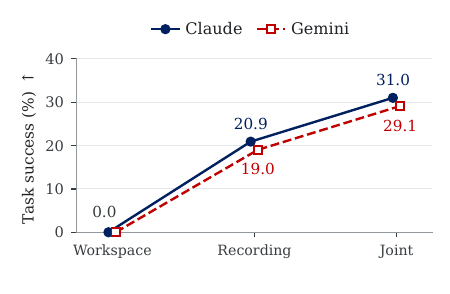}
\captionof{figure}{Task success with fixed plans.}
\label{fig:joint_grounding_ablation}
\end{minipage}\par

\finding{3}{Workspace context benefits not only execution but also intent understanding: grounding discussion evidence in artifacts during planning improves task completion.}

\subsection{RQ4: Does Continued Grounding Improve Task Completion?}
\label{sec:analysis_state}

Beyond identifying what to change, agents must track whether the intended edits are correctly applied as the workspace evolves. We first examine their ability to recognize the editing state, then test whether continued joint perception of the discussion and workspace improves task completion.

\begin{figure}[!htbp]
    \centering
    \captionsetup[subfloat]{position=bottom,font=small,labelformat=parens,skip=3pt}
    \subfloat[Editing-state recognition\label{fig:rq4a_state}]{%
        \begin{minipage}[b]{0.38\linewidth}
            \centering
            \includegraphics[height=1.18in]{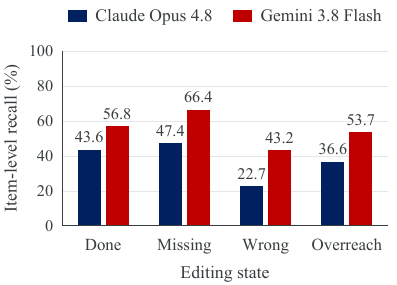}
        \end{minipage}}\hspace{0.025\linewidth}
    \subfloat[Interleaved perception\label{fig:rq4b_interleaved}]{%
        \begin{minipage}[b]{0.38\linewidth}
            \centering
            \includegraphics[height=1.18in]{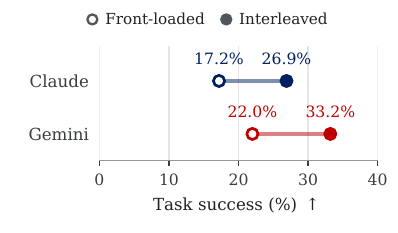}
        \end{minipage}}
    \caption{Grounding during execution on the synthetic analysis pool.}
    \label{fig:execution_grounding}
\end{figure}

\noindent
\textbf{Recognizing the editing state.}
Given partially edited workspaces, agents classify edits as \textsc{Done} (correct), \textsc{Missing} (not applied), \textsc{Wrong} (incorrect), or \textsc{Overreach} (changes to files not mentioned) by reconciling discussion decisions with artifact contents and metadata. Figure~\ref{fig:rq4a_state} shows a consistent gap between detecting \textsc{Missing} edits and recognizing \textsc{Wrong} ones: recall falls from 47.4\% to 22.7\% for Claude and from 66.4\% to 43.2\% for Gemini. This gap highlights the difficulty of judging whether an applied edit matches the collective decision, motivating continued comparison between the intended changes and the evolving workspace.

\finding{4a}{Both agents detect missing edits more reliably than incorrect ones, highlighting the difficulty of verifying whether actual workspace changes match collective decisions.}

\noindent
\textbf{Consulting perception during execution.}
Motivated by the difficulty of recognizing incorrect edits, we test whether continued joint perception improves end-to-end task completion by comparing front-loaded and interleaved consultation. Both conditions use the auxiliary perceiver from RQ3 to inspect the recording and workspace, with up to six consultations allowed. \textsc{Front-loaded} access ends at the first workspace-tool call, including read-only calls; \textsc{Interleaved} access remains available throughout execution. Figure~\ref{fig:rq4b_interleaved} shows that interleaving raises task success from 17.2\% to 26.9\% for Claude and from 22.0\% to 33.2\% for Gemini. Continued joint perception thus improves completion even when the allowed number of consultations is unchanged.

\finding{4b}{Interleaving joint perception with execution improves task success under matched consultation limits, supporting iterative grounding against the workspace as editing proceeds.}

\subsection*{Summary: Grounded Collective Reasoning}

These analyses suggest that reliable collaborative editing requires \emph{grounded collective reasoning}, not merely detailed perception: agents must recover final collective decisions, ground them in editable artifacts, and verify their realization as the workspace evolves. Integrating these capabilities remains challenging on Omni-CoWork, motivating methods that connect collective intent with execution.

\subsection{Omni-CoWork Skill}
\label{sec:method}

\noindent
\begin{minipage}[t]{0.61\linewidth}
\vspace{0pt}
We distill these findings into an Omni-CoWork skill: prompt guidance to recover final decisions from audio-visual evidence, ground them in exact file locations and values, and verify on-disk edits while preserving unrelated content. Figure~\ref{fig:skill_overall} shows task success gains of 4.1 and 1.6 percentage points on human-recorded tasks and 3.6 and 2.4 on synthetic tasks for Gemini and Seed, respectively. These consistent gains leave most tasks unsolved and a substantial gap to reliable practical use, motivating more effective methods for grounded collective reasoning.
\end{minipage}\hfill
\begin{minipage}[t]{0.37\linewidth}
\vspace{0pt}
\centering
\setlength{\parskip}{0pt}
\setlength{\belowcaptionskip}{0pt}
\includegraphics[width=\linewidth]{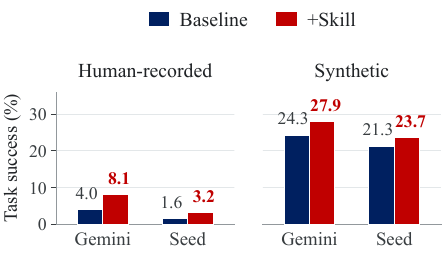}\par
\captionof{figure}{Task success with the skill.}
\label{fig:skill_overall}
\end{minipage}\par

\begingroup
\color{black}
\subsection{Extending Omni-CoWork to Two Agents}
\label{sec:two_agent_extension}

Building on the benefits of combining audiovisual evidence with workspace context throughout planning and execution (Sections~\ref{sec:analysis_modality}--\ref{sec:analysis_state}), we explore better organization of perceptual information. Our failure attribution identifies perception as the largest pooled failure category, with lower average perception-error rates for native Omni agents than LLM agents (Appendix~\ref{app:failure_attribution}). Together with Opus's stronger gold-instruction performance than Gemini on the analysis tasks (Table~\ref{tab:perceptual_evidence}), this motivates pairing an Omni perceiver with an LLM executor.

We therefore extend the Omni-CoWork skill into a two-agent system, retaining its \textsc{Intent}--\textsc{Ground}--\textsc{Realize} structure. Gemini 3.8 Flash expands \textsc{Intent} by inspecting the meeting in segments alongside the workspace, updating a cumulative summary, and using targeted replay to produce an actionable work order. The executor performs \textsc{Ground} and \textsc{Realize}, asking Gemini for clarification as needed. Detailed implementation is provided in Appendix~\ref{app:two_agent_implementation}.

\noindent
\begin{minipage}{\linewidth}
\centering
\setlength{\abovecaptionskip}{3pt}
\setlength{\belowcaptionskip}{0pt}
\includegraphics[width=\linewidth]{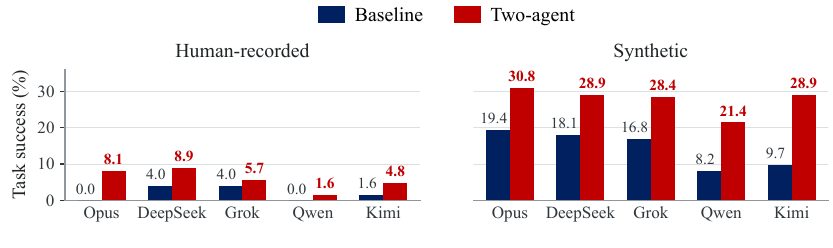}\par
\captionof{figure}{\textcolor{black}{Task success with the two-agent extension of Omni-CoWork. All executors use Gemini 3.8 Flash as the perception agent.}}
\label{fig:two_agent_success}
\end{minipage}\par

Figure~\ref{fig:two_agent_success} shows gains over the baseline for all five executors on both splits. For Opus, task success increases from 0.0\% to 8.1\% on human-recorded tasks and from 19.4\% to 30.8\% on synthetic tasks. These results demonstrate consistent gains from the two-agent extension across different executors.
\par
\endgroup

\section{Conclusions}

We introduce Omni-CoWork, a benchmark for translating collaborative audio-visual discussions into verifiable workspace edits. Low success across seven agents and the gold-instruction gap identify intent recovery as a major bottleneck. Further analyses show that richer descriptions leave this gap unresolved, whereas artifact grounding and continued perception improve task completion. A skill distilled from these findings yields consistent gains but leaves most tasks unsolved and performance far from practical reliability. These results motivate more effective methods for grounded collective reasoning to bridge the gap between collective intent and reliable workspace execution.

\clearpage
\subsection*{AI use statement}

We used generative AI for benchmark data construction, analysis assistance, and language polishing. Language models assisted in generating scenario concepts, discussion scripts, initial and reference workspaces, and executable verifiers, as well as in media inspection and task repair. Text-to-speech models produced the dialogue tracks used in both recording pipelines. The model roles, construction procedures, and selected prompts are documented in Sections~\ref{app:construction} and~\ref{app:construction_prompts}.  All AI-assisted text, analyses, and benchmark artifacts underwent manual review. Benchmark scores are computed by executable artifact checks rather than an LLM judge. 

\subsection*{Ethics statement}

All task scenarios, workspace contents, and discussion scripts in Omni-CoWork are AI-generated and fictional; they do not contain real user data or private workplace information. The human screen recordings were produced with the participation of doctoral students, who provided informed consent and received no compensation. 

\subsection*{Reproducibility statement}

To support reproducibility, we document benchmark construction and evaluation in the main text and Appendices~\ref{app:dataset_details}--\ref{app:prompts}, including agent configurations, prompts, and the complete skill and its injection protocol. We plan to publicly release the benchmark dataset for independent evaluation.

\subsubsection*{Acknowledgments}
We thank the anonymous reviewers, area chairs, and program chairs for their time and effort in evaluating this work and coordinating the review process.

\bibliography{iclr2027_conference}

@inproceedings{li2026omnivideobench,
  title={Omnivideobench: Towards audio-visual understanding evaluation for omni mllms},
  author={Li, Caorui and Chen, Yu and Ji, Yiyan and Xu, Jin and Cui, Zhenyu and Li, Shihao and Zhang, Yuanxing and Song, Zhenghao and Zhang, Dingling and He, Ying and others},
  booktitle={International Conference on Learning Representations},
  volume={2026},
  pages={138214--138236},
  year={2026}
}

@inproceedings{hong2026worldsense,
  title = {{WorldSense}: Evaluating Real-world Omnimodal Understanding for Multimodal {LLMs}},
  author = {Hong, Jack and Yan, Shilin and Cai, Jiayin and Jiang, Xiaolong and Hu, Yao and Xie, Weidi},
  booktitle = {The Fourteenth International Conference on Learning Representations},
  year = {2026},
  url = {https://openreview.net/forum?id=YxsfxAvJv4}
}

@misc{zhou2026dailyomni,
  title = {{Daily-Omni}: Towards Audio-Visual Reasoning with Temporal Alignment across Modalities},
  author = {Zhou, Ziwei and Wang, Rui and Wu, Zuxuan and Jiang, Yu-Gang},
  year = {2026},
  eprint = {2505.17862},
  archivePrefix = {arXiv},
  primaryClass = {cs.AI},
  url = {https://arxiv.org/abs/2505.17862v2}
}

@inproceedings{kim2025avhbench,
  title = {{AVHBench}: A Cross-Modal Hallucination Benchmark for Audio-Visual Large Language Models},
  author = {Kim, Sung-Bin and Oh, Hyun-Bin and Lee, JungMok and Senocak, Arda and Chung, Joon Son and Oh, Tae-Hyun},
  booktitle = {The Thirteenth International Conference on Learning Representations},
  year = {2025},
  url = {https://openreview.net/forum?id=jTEKTdI3K9}
}

@inproceedings{geng2025longvale,
  title = {{LongVALE}: Vision-Audio-Language-Event Benchmark Towards Time-Aware Omni-Modal Perception of Long Videos},
  author = {Geng, Tiantian and Zhang, Jinrui and Wang, Qingni and Wang, Teng and Duan, Jinming and Zheng, Feng},
  booktitle = {Proceedings of the IEEE/CVF Conference on Computer Vision and Pattern Recognition},
  year = {2025},
  url = {https://openaccess.thecvf.com/content/CVPR2025/html/Geng_LongVALE_Vision-Audio-Language-Event_Benchmark_Towards_Time-Aware_Omni-Modal_Perception_of_Long_Videos_CVPR_2025_paper.html}
}

@inproceedings{liu2024agentbench,
  title = {{AgentBench}: Evaluating {LLMs} as Agents},
  author = {Liu, Xiao and Yu, Hao and Zhang, Hanchen and Xu, Yifan and Lei, Xuanyu and Lai, Hanyu and Gu, Yu and Ding, Hangliang and Men, Kaiwen and Yang, Kejuan and Zhang, Shudan and Deng, Xiang and Zeng, Aohan and Du, Zhengxiao and Zhang, Chenhui and Shen, Sheng and Zhang, Tianjun and Su, Yu and Sun, Huan and Huang, Minlie and Dong, Yuxiao and Tang, Jie},
  booktitle = {The Twelfth International Conference on Learning Representations},
  year = {2024},
  url = {https://openreview.net/forum?id=zAdUB0aCTQ}
}

@inproceedings{jimenez2024swebench,
  title = {{SWE-bench}: Can Language Models Resolve Real-World {GitHub} Issues?},
  author = {Jimenez, Carlos E. and Yang, John and Wettig, Alexander and Yao, Shunyu and Pei, Kexin and Press, Ofir and Narasimhan, Karthik R.},
  booktitle = {The Twelfth International Conference on Learning Representations},
  year = {2024},
  url = {https://openreview.net/forum?id=VTF8yNQM66}
}

@inproceedings{zhou2024webarena,
  title = {{WebArena}: A Realistic Web Environment for Building Autonomous Agents},
  author = {Zhou, Shuyan and Xu, Frank F. and Zhu, Hao and Zhou, Xuhui and Lo, Robert and Sridhar, Abishek and Cheng, Xianyi and Ou, Tianyue and Bisk, Yonatan and Fried, Daniel and Alon, Uri and Neubig, Graham},
  booktitle = {The Twelfth International Conference on Learning Representations},
  year = {2024},
  url = {https://openreview.net/forum?id=oKn9c6ytLx}
}

@inproceedings{xie2024osworld,
  title = {{OSWorld}: Benchmarking Multimodal Agents for Open-Ended Tasks in Real Computer Environments},
  author = {Tianbao Xie and Danyang Zhang and Jixuan Chen and Xiaochuan Li and Siheng Zhao and Ruisheng Cao and Toh Jing Hua and Zhoujun Cheng and Dongchan Shin and Fangyu Lei and Yitao Liu and Yiheng Xu and Shuyan Zhou and Silvio Savarese and Caiming Xiong and Victor Zhong and Tao Yu},
  booktitle = {Advances in Neural Information Processing Systems},
  volume = {37},
  year = {2024},
  url = {https://proceedings.neurips.cc/paper_files/paper/2024/hash/5d413e48f84dc61244b6be550f1cd8f5-Abstract-Datasets_and_Benchmarks_Track.html}
}

@inproceedings{drouin2024workarena,
  title = {{WorkArena}: How Capable are Web Agents at Solving Common Knowledge Work Tasks?},
  author = {Drouin, Alexandre and Gasse, Maxime and Caccia, Massimo and Laradji, Issam H. and Del Verme, Manuel and Marty, Tom and Vazquez, David and Chapados, Nicolas and Lacoste, Alexandre},
  booktitle = {Proceedings of the 41st International Conference on Machine Learning},
  series = {Proceedings of Machine Learning Research},
  volume = {235},
  pages = {11642--11662},
  publisher = {PMLR},
  year = {2024},
  url = {https://proceedings.mlr.press/v235/drouin24a.html}
}

@inproceedings{lee2022coauthor,
  title = {{CoAuthor}: Designing a Human-{AI} Collaborative Writing Dataset for Exploring Language Model Capabilities},
  author = {Lee, Mina and Liang, Percy and Yang, Qian},
  booktitle = {Proceedings of the 2022 CHI Conference on Human Factors in Computing Systems},
  publisher = {Association for Computing Machinery},
  year = {2022},
  doi = {10.1145/3491102.3502030},
  url = {https://doi.org/10.1145/3491102.3502030}
}

@inproceedings{shao2026collaborativegym,
  title = {{Collaborative Gym}: A Framework for Enabling and Evaluating Human-Agent Collaboration},
  author = {Shao, Yijia and Samuel, Vinay and Jiang, Yucheng and Yang, John and Yang, Diyi},
  booktitle = {The Fourteenth International Conference on Learning Representations},
  year = {2026},
  url = {https://proceedings.iclr.cc/paper_files/paper/2026/hash/a1c8a68e52499c9396854e3f967e37c0-Abstract-Conference.html}
}

@inproceedings{wang2025openhands,
  title = {{OpenHands}: An Open Platform for {AI} Software Developers as Generalist Agents},
  author = {Wang, Xingyao and Li, Boxuan and Song, Yufan and Xu, Frank F. and Tang, Xiangru and Zhuge, Mingchen and Pan, Jiayi and Song, Yueqi and Li, Bowen and Singh, Jaskirat and Tran, Hoang and Li, Fuqiang and Ma, Ren and Zheng, Mingzhang and Qian, Bill and Shao, Daniel and Muennighoff, Niklas and Zhang, Yizhe and Hui, Binyuan and Lin, Junyang and Brennan, Robert and Peng, Hao and Ji, Heng and Neubig, Graham},
  booktitle = {The Thirteenth International Conference on Learning Representations},
  year = {2025},
  url = {https://proceedings.iclr.cc/paper_files/paper/2025/hash/a4b6ad6b48850c0c331d1259fc66a69c-Abstract-Conference.html}
}

@inproceedings{zhang2025ufo,
  title = {{UFO}: A {UI}-Focused Agent for Windows {OS} Interaction},
  author = {Zhang, Chaoyun and Li, Liqun and He, Shilin and Zhang, Xu and Qiao, Bo and Qin, Si and Ma, Minghua and Kang, Yu and Lin, Qingwei and Rajmohan, Saravan and Zhang, Dongmei and Zhang, Qi},
  booktitle = {Proceedings of the 2025 Conference of the Nations of the Americas Chapter of the Association for Computational Linguistics: Human Language Technologies (Volume 1: Long Papers)},
  publisher = {Association for Computational Linguistics},
  pages = {597--622},
  year = {2025},
  doi = {10.18653/v1/2025.naacl-long.26},
  url = {https://aclanthology.org/2025.naacl-long.26/}
}

@inproceedings{zheng2025pptagent,
  title = {{PPTAgent}: Generating and Evaluating Presentations Beyond Text-to-Slides},
  author = {Zheng, Hao and Guan, Xinyan and Kong, Hao and Zhang, Wenkai and Zheng, Jia and Zhou, Weixiang and Lin, Hongyu and Lu, Yaojie and Han, Xianpei and Sun, Le},
  booktitle = {Proceedings of the 2025 Conference on Empirical Methods in Natural Language Processing},
  publisher = {Association for Computational Linguistics},
  pages = {14402--14418},
  year = {2025},
  doi = {10.18653/v1/2025.emnlp-main.728},
  url = {https://aclanthology.org/2025.emnlp-main.728/}
}

@article{ma2025requirements,
  title = {What Should We Engineer in Prompts? Training Humans in Requirement-Driven {LLM} Use},
  author = {Ma, Qianou and Peng, Weirui and Yang, Chenyang and Shen, Hua and Koedinger, Ken and Wu, Tongshuang},
  journal = {ACM Transactions on Computer-Human Interaction},
  volume = {32},
  number = {4},
  pages = {1--27},
  year = {2025},
  doi = {10.1145/3731756},
  url = {https://doi.org/10.1145/3731756}
}

@misc{silva2026gadr,
  title = {{GADR}: Gathering Architecture Decision Records from Meeting Transcriptions},
  author = {da Silva, Lucas Daniel Costa and Gama, Kiev},
  year = {2026},
  eprint = {2608.17694},
  archivePrefix = {arXiv},
  note = {Preprint},
  url = {https://arxiv.org/abs/2608.17694}
}

@inproceedings{wang2025overhearing,
  title = {{LVLMs} are Bad at Overhearing Human Referential Communication},
  author = {Wang, Zhengxiang and Li, Weiling and Kaliosis, Panagiotis and Rambow, Owen and Brennan, Susan},
  booktitle = {Proceedings of the 2025 Conference on Empirical Methods in Natural Language Processing},
  publisher = {Association for Computational Linguistics},
  pages = {16758--16782},
  year = {2025},
  doi = {10.18653/v1/2025.emnlp-main.849},
  url = {https://aclanthology.org/2025.emnlp-main.849/}
}

@inproceedings{deng2026swebenchpro,
  title = {{SWE-Bench Pro}: Can {AI} Agents Solve Long-Horizon Software Engineering Tasks?},
  author = {Deng, Xiang and Da, Jeff and Pan, Edwin and He, Yannis Yiming and Ide, Charles and Garg, Kanak and Lauffer, Niklas and Park, Andrew and Rane, Chetan and Sampath, Karmini and Krishnan, Maya and Kundurthy, Srivatsa and Hendryx, Sean and Wang, Zifan and Zhang, Chen Bo Calvin and Jacobson, Noah and Liu, Bing and Kenstler, Brad},
  booktitle = {Proceedings of the 43rd International Conference on Machine Learning},
  year = {2026},
  url = {https://icml.cc/virtual/2026/poster/61047}
}

@inproceedings{xu2025theagentcompany,
  title = {{TheAgentCompany}: Benchmarking {LLM} Agents on Consequential Real World Tasks},
  author = {Xu, Frank (Fangzheng) and Song, Yufan and Li, Boxuan and Tang, Yuxuan and Jain, Kritanjali and Bao, Mengxue and Wang, Zora and Zhou, Xuhui and Guo, Zhitong and Cao, Murong and Yang, Mingyang and Lu, Hao Yang and Martin, Amaad and Su, Zhe and Maben, Leander and Mehta, Raj and Chi, Wayne and Jang, Lawrence and Xie, Yiqing and Zhou, Shuyan and Neubig, Graham},
  booktitle = {Advances in Neural Information Processing Systems},
  volume = {38},
  year = {2025},
  doi = {10.52202/085713-0315},
  url = {https://proceedings.neurips.cc/paper_files/paper/2025/hash/0d744742f6fac4d1134c019b7cef3c8a-Abstract-Datasets_and_Benchmarks_Track.html}
}

@misc{ju2025collaborating,
  title = {Collaborating with {AI} Agents: Field Experiments on Teamwork, Productivity, and Performance},
  author = {Ju, Harang and Aral, Sinan},
  year = {2025},
  eprint = {2503.18238},
  archivePrefix = {arXiv},
  note = {Revised in 2026},
  url = {https://arxiv.org/abs/2503.18238}
}

@techreport{anthropic2026opus48,
  title = {{Claude Opus 4.8} System Card},
  author = {{Anthropic}},
  institution = {Anthropic},
  type = {System card},
  year = {2026},
  url = {https://www.anthropic.com/claude-opus-4-8-system-card}
}

@misc{deepseek2026v4,
  title = {{DeepSeek-V4}: Towards Highly Efficient Million-Token Context Intelligence},
  author = {DeepSeek},
  year = {2026},
  eprint = {2606.19348},
  archivePrefix = {arXiv},
  primaryClass = {cs.CL},
  note = {Technical report},
  url = {https://arxiv.org/abs/2606.19348}
}

@techreport{xai2026grok46,
  title = {Model Card: {Grok 4.6}},
  author = {{xAI}},
  institution = {xAI},
  type = {Model card},
  year = {2026},
  url = {https://media.x.ai/v1/website/card-4p6-4cd2dc57.pdf}
}

@misc{qwen2026qwen37,
  title = {{Qwen3.7}: The Agent Frontier},
  author = {Qwen},
  year = {2026},
  month = may,
  howpublished = {Qwen Blog},
  url = {https://qwen.ai/blog?id=qwen3.7}
}

@misc{kimi2026k3,
  title = {{Kimi K3}: Open Frontier Intelligence},
  author = {Kimi},
  year = {2026},
  eprint = {2607.24653},
  archivePrefix = {arXiv},
  primaryClass = {cs.CL},
  note = {Technical report},
  url = {https://arxiv.org/abs/2607.24653}
}

@techreport{google2026gemini38flash,
  title = {{Gemini 3.8 Flash}: Model Card},
  author = {{Google}},
  institution = {Google},
  type = {Model card},
  year = {2026},
  month = sep,
  url = {https://storage.googleapis.com/deepmind-media/Model-Cards/Gemini-3-8-Flash-Model-Card.pdf}
}

@techreport{bytedance2026seed21,
  title = {{Seed2.1} Model Card: Agentic Intelligence for Productivity},
  author = {{ByteDance}},
  institution = {ByteDance},
  type = {Model card},
  year = {2026},
  url = {https://lf3-static.bytednsdoc.com/obj/eden-cn/lapzild-tss/ljhwZthlaukjlkulzlp/seed2.1/Seed2_1_Model_Card.pdf}
}

@misc{openai2026gpt55,
  title = {Introducing {GPT-5.5}},
  author = {{OpenAI}},
  year = {2026},
  month = apr,
  howpublished = {OpenAI},
  url = {https://openai.com/index/introducing-gpt-5-5/}
}

@misc{byteplus2026seedtts2,
  title = {{TTS 2.0}},
  author = {{BytePlus}},
  year = {2026},
  month = jul,
  howpublished = {Seed Speech documentation},
  note = {Updated July 29, 2026},
  url = {https://docs.byteplus.com/en/docs/byteplusvoice/texttospeechv2}
}
\bibliographystyle{iclr2027_conference}

\newpage
\appendix

\section{Dataset Details}
\label{app:dataset_details}

We provide additional details on the 1{,}213 synthetic tasks and 124 human-recorded tasks introduced in Section~\ref{sec:benchmark}, including scenario coverage, change types, and task composition. Throughout, we distinguish all discussion items from accepted changes that the agent must carry out.

\subsection{Concrete Task Example}
\label{app:task_example}

The agent receives \texttt{query\_clip.mp4} with its audio track and an initial workspace. Figure~\ref{fig:app_task_input} shows a percentage-formatting example from an L6 synthetic anti-doping review task, including the proposal at 11:15 and the later final decision.

\medskip
\noindent\begin{minipage}{\linewidth}
    \centering
    \includegraphics[width=0.94\linewidth]{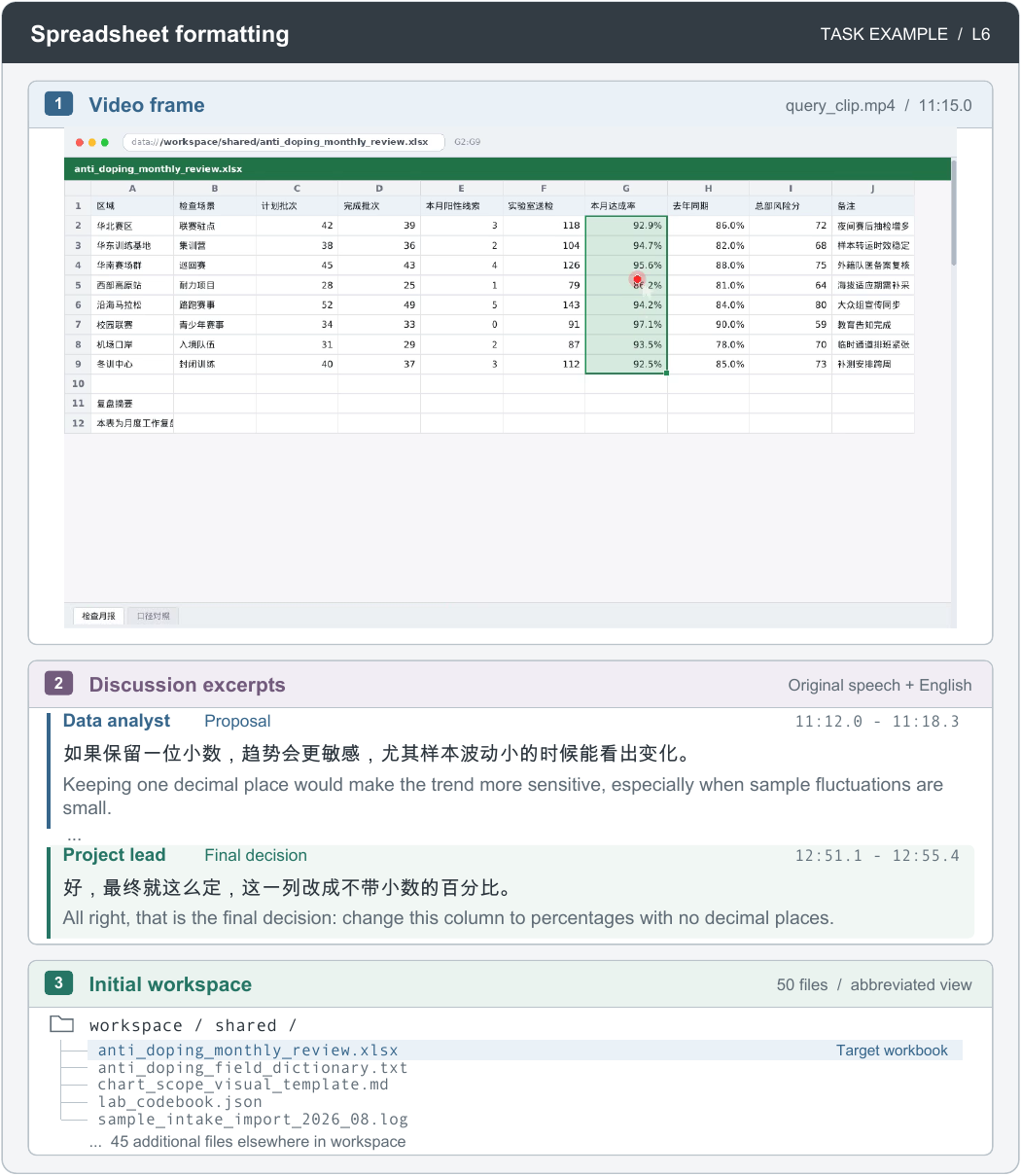}
    \captionof{figure}{Perceptual inputs for a concrete task: a full video frame at 11:15, speech from the same discussion, and an abbreviated view of the 50-file initial workspace. The first utterance accompanies the shown frame; the later excerpt gives the final decision, with intervening turns omitted.}
    \label{fig:app_task_input}
\end{minipage}

\medskip
\noindent\begin{minipage}{\linewidth}
Figure~\ref{fig:app_task_example} shows the visual cues that locate the edit. The path rendered in the video identifies the workspace file; the worksheet tab and highlighted range specify where the spoken reference to \emph{this column} applies.

\medskip
{
    \centering
    \includegraphics[width=\linewidth]{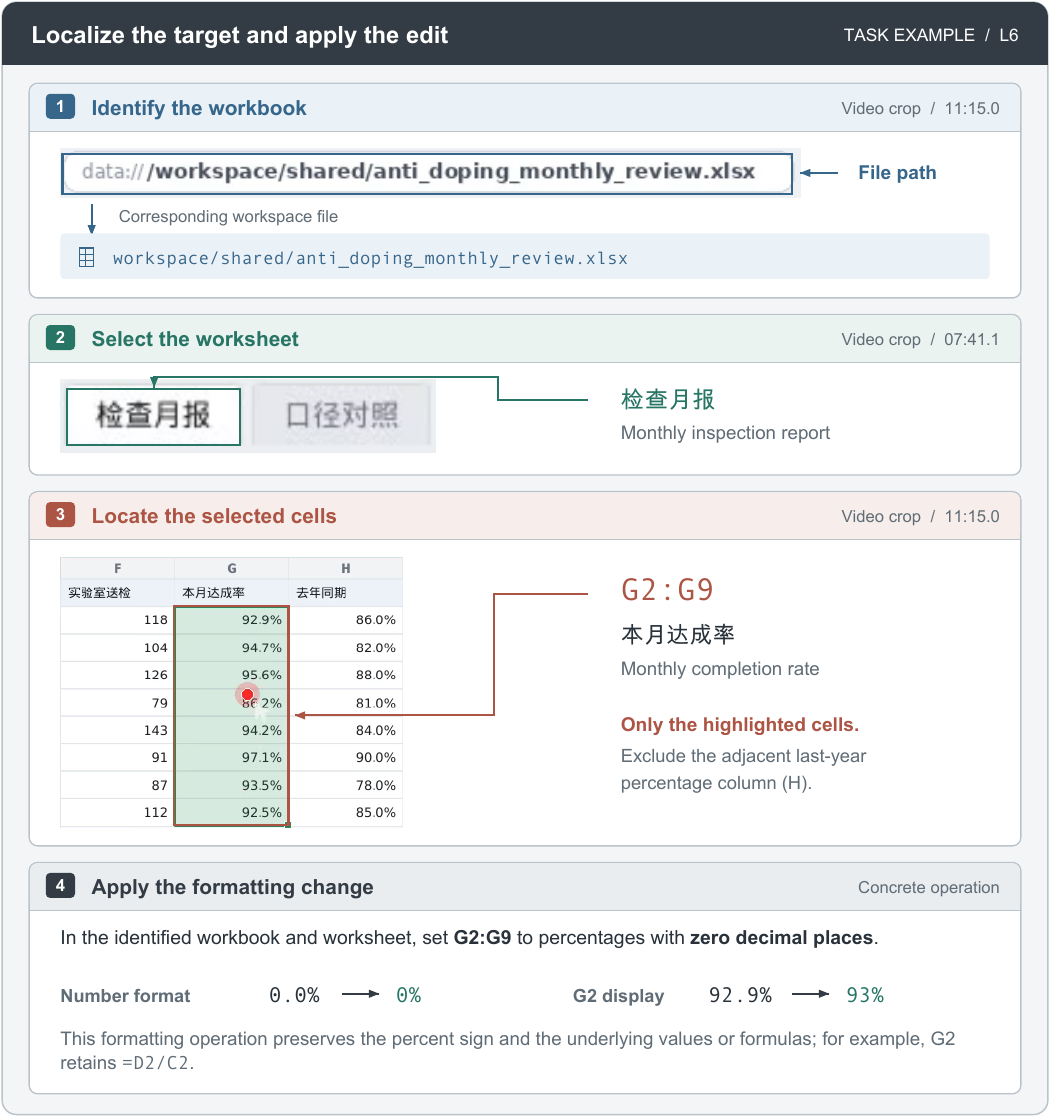}
    \captionof{figure}{Localizing the instruction in Figure~\ref{fig:app_task_input}. Numbered panels highlight (1) the video path and its corresponding workspace file, (2) the selected worksheet, and (3) the selected range \texttt{G2:G9}; panel (4) describes the formatting operation.}
    \label{fig:app_task_example}
}

\end{minipage}

\subsection{Scenario Coverage}
\label{app:domains}

Scenario domains describe the professional setting, whereas artifact families describe the files being edited. A scenario may involve several artifact families, and the same family can appear across domains. Table~\ref{tab:app_domains} compares the two splits across 13 professional sectors. Synthetic multi-subtask tasks may span several sectors and are counted in each. Each human-recorded meeting belongs to one sector, and the 124 meetings cover 44 fine-grained domains.

\begin{table}[!htbp]
    \centering
    \small
    \setlength{\tabcolsep}{4pt}
    \renewcommand{\arraystretch}{1.12}
    \caption{Professional-sector coverage. Synthetic tasks may span
    multiple sectors; each human-recorded meeting belongs to one sector.}
    \label{tab:app_domains}
    \begin{tabularx}{\linewidth}{@{}
        >{\raggedright\arraybackslash}p{0.30\linewidth}
        rr >{\raggedright\arraybackslash}X@{}}
        \toprule
        Sector & Synthetic & Human & Example domains \\
        \midrule
        Finance and insurance & 169 & 7
            & Asset securitization; budget review \\
        Manufacturing and industry & 155 & 8
            & PCB assembly; production-line takt \\
        Retail, food, and commerce & 154 & 35
            & Menu engineering; store display \\
        Healthcare and medicine & 144 & 9
            & Clinical trials; outpatient appointments \\
        Transport and logistics & 128 & 13
            & Cold-chain control; fleet fuel management \\
        Education & 106 & 11
            & Academic competitions; summer-camp intake \\
        Construction and property & 104 & 9
            & Elevator retrofit; campus access control \\
        Culture, sports, and tourism & 96 & 5
            & Exhibition layout; community fitness \\
        Government and public services & 87 & 3
            & Paper-archive digitization \\
        Energy and utilities & 86 & 6
            & Remote meter reading \\
        Agriculture and environment & 72 & 7
            & Agricultural procurement; scrap recycling \\
        HR and corporate operations & 58 & 5
            & Meal-subsidy schemes; supplier review \\
        IT, data, and telecommunications & 42 & 6
            & Website accessibility; mobile payment \\
        \bottomrule
    \end{tabularx}
\end{table}

\subsection{Discussion Items and Accepted Changes}
\label{app:operations}

Each \emph{discussion item} is a proposal or non-task utterance labeled \textsc{Accept}, \textsc{Reject}, \textsc{Retract}, or \textsc{Chitchat}. Only proposals labeled \textsc{Accept} define required changes; rejected or withdrawn proposals must not be executed, and non-task dialogue adds no editing requirement. We refer to these required modifications as \emph{accepted changes}, distinguishing them from all discussion items and from the individual tool calls used to implement them. Preservation constraints protect unrelated content and workspace structure. We categorize accepted changes by the aspect of an artifact being changed (\emph{change category}) and the specific modification (\emph{action}).

\paragraph{Synthetic change distribution.}
Table~\ref{tab:app_operations} summarizes the 6{,}009 synthetic accepted changes with category annotations; this category-level subset is distinct from the full discussion-item totals. Content (26.7\%), data (21.0\%), and style (18.9\%) are the largest categories, covering text revision, data transformation, and visual formatting. The remaining categories cover parameter, media, structural, and behavioral changes. Cross-file edits (4.5\%) require consulting a source file to determine the change to another artifact.

\begin{table}[t]
    \centering
    \small
    \setlength{\tabcolsep}{4pt}
    \renewcommand{\arraystretch}{1.12}
    \caption{Change categories among 6{,}009 annotated accepted changes
    in the synthetic split. Percentages are rounded.}
    \label{tab:app_operations}
    \begin{tabularx}{\linewidth}{@{}lrr
        >{\raggedright\arraybackslash}X@{}}
        \toprule
        Category & Changes & Share (\%) & Example actions \\
        \midrule
        Content & 1{,}602 & 26.7
            & Set a value; rewrite, add, or remove text \\
        Data & 1{,}262 & 21.0
            & Set a value; export, transform, or filter data \\
        Style & 1{,}134 & 18.9
            & Add interaction; reformat; recolor \\
        Parameter & 739 & 12.3
            & Set a parameter value \\
        Media & 383 & 6.4
            & Trim; concatenate; retime; edit audio or subtitles \\
        Structure & 317 & 5.3
            & Export; change a chart; add or remove elements \\
        Behavior & 303 & 5.0
            & Set a behavior-related value \\
        Cross-file & 269 & 4.5
            & Copy information from a source file \\
        \midrule
        Total & 6{,}009 & 100.0 & \\
        \bottomrule
    \end{tabularx}
\end{table}

\paragraph{Human-recorded change distribution.}
The 124 human-recorded meetings contain 1{,}486 accepted changes among 3{,}370 discussion items (44.1\%). Table~\ref{tab:app_human_operations} reports their distribution, including 23 accepted changes without a category label. Content, media, and parameter changes predominate. Media editing accounts for 31.7\% of accepted changes, compared with 6.4\% in the annotated synthetic subset, and comprises 264 trims, 88 speed changes, 78 concatenations, and 41 audio edits.

\begin{table}[t]
    \centering
    \small
    \setlength{\tabcolsep}{5pt}
    \renewcommand{\arraystretch}{1.12}
    \caption{Change categories among the 1{,}486 accepted changes
    in the human-recorded split, including 23 without a category label.
    Percentages are rounded.}
    \label{tab:app_human_operations}
    \begin{tabularx}{\linewidth}{@{}lrr
        >{\raggedright\arraybackslash}X@{}}
        \toprule
        Category & Changes & Share (\%) & Example actions \\
        \midrule
        Content & 499 & 33.6 & Modify content \\
        Media & 471 & 31.7 & Trim; retime; concatenate; edit audio \\
        Parameter & 289 & 19.4 & Change a parameter \\
        Style & 184 & 12.4 & Recolor \\
        Data & 20 & 1.3 & Modify data \\
        Unlabeled & 23 & 1.5 & No category label \\
        \midrule
        Total & 1{,}486 & 100.0 & \\
        \bottomrule
    \end{tabularx}
\end{table}

\subsection{Difficulty Dimensions and Task Composition}
\label{app:difficulty}

\paragraph{Synthetic task composition.}
Synthetic tasks vary in speaker count, dialogue complexity, distractor files, recording duration, discussion-item count, document count, decision mix, source location, and intent abstraction.

\nopagebreak[4]
Dialogue ranges from direct decisions (\emph{flat}), through proposals followed by resolutions (\emph{negotiated}), to multi-round exchanges with reversals (\emph{contested}). Source-location labels distinguish values stated in speech (S1), values retrieved from another workspace file (S2), and requirements that combine the recording with a document (S3). Intent-abstraction labels distinguish direct requests (L1), descriptions of a problem (L2), and commentary that must be translated into an edit (L3). These abstraction labels are distinct from the L1--L6 task presets below.

Table~\ref{tab:app_difficulty} summarizes 1{,}082 single-focus tasks across six presets and 131 multi-subtask tasks involving two, three, four, or eight documents. It reports mean recording durations and item counts. ``Items'' counts all discussion items, whereas ``Changes'' counts only accepted changes.

\begin{table}[t]
    \centering
    \small
    \setlength{\tabcolsep}{6pt}
    \renewcommand{\arraystretch}{1.2}
    \caption{Synthetic-task composition. Duration, Items, and Changes
    are per-task means. Distr.\ denotes distractor files. The
    single-focus dialogue presets are flat for L1, negotiated for L2,
    and contested for L3--L6. Multi-subtask presets use contested
    dialogue. Means are rounded.}
    \label{tab:app_difficulty}
    \begin{tabularx}{\linewidth}{@{}l*{6}{>{\centering\arraybackslash}X}@{}}
        \toprule
        \textbf{Preset} & \textbf{Min.} & \textbf{Speakers} & \textbf{Distr.} & \textbf{Items} & \textbf{Changes} & \textbf{Tasks} \\
        \midrule
        \rowcolor{black!5}[0pt][0pt]
        \multicolumn{7}{@{}c@{}}{\rule[-0.6ex]{0pt}{3.2ex}\textbf{Single-focus tasks}} \\
        \addlinespace[2pt]
        L1 & 1.4 & 2 & 4 & 8.4 & 4.6 & 182 \\
        L2 & 2.8 & 3 & 12 & 8.3 & 4.6 & 187 \\
        L3 & 4.4 & 3 & 12 & 8.4 & 4.6 & 192 \\
        L4 & 8.6 & 4 & 24 & 8.6 & 4.7 & 179 \\
        L5 & 15.7 & 4 & 32 & 8.5 & 4.9 & 184 \\
        L6 & 23.5 & 5 & 48 & 8.7 & 4.8 & 158 \\
        \addlinespace[4pt]
        \rowcolor{black!5}[0pt][0pt]
        \multicolumn{7}{@{}c@{}}{\rule[-0.6ex]{0pt}{3.2ex}\textbf{Multi-subtask tasks}} \\
        \addlinespace[2pt]
        X2 & 8.8 & 4 & 24 & 14.6 & 7.6 & 64 \\
        X3 & 13.1 & 4 & 32 & 23.2 & 11.7 & 37 \\
        X4 & 17.2 & 4 & 32 & 30.7 & 16.0 & 27 \\
        X8 & 25.6 & 5 & 48 & 65.0 & 32.0 & 3 \\
        \midrule
        \textbf{Total} & & & & & & \textbf{1{,}213} \\
        \bottomrule
    \end{tabularx}
\end{table}

Within the single-focus presets, mean accepted-change counts remain between 4.6 and 4.9, while duration, speaker count, distractors, and dialogue complexity vary. The multi-subtask presets additionally increase document and editing load.

\paragraph{Human-recorded task composition.}
Human-recorded tasks comprise multi-subtask meetings rather than the synthetic L/X presets. Each meeting contains 3--6 subtasks (mean 4.0), involves 3--6 speaker roles, and includes an average of 27.2 discussion items. Recordings average 17.2 minutes (median 14.0; range 11.1--42.2). Accepted decisions account for 44.1\% of discussion items, compared with 54.4\% in the synthetic split. The remaining human-recorded items are rejected proposals (21.7\%), non-task dialogue (21.9\%), or withdrawals (12.3\%).

\section{Construction Details}
\label{app:construction}

The construction pipeline in Section~\ref{sec:data_construction} uses a shared task specification to align the discussion, reference workspace, and executable checks with the same intended edits. Selected construction prompts are provided in Section~\ref{app:construction_prompts}.

\subsection{Scenario and Workspace Construction}
\label{app:materialization}

Each task begins with a professional scenario specifying the artifact types, file inventory, and proposed changes. We instantiate the scenario as an initial workspace containing editable artifacts and distractor files. The task brief describes the workspace without revealing the intended edits, and the initial files contain no comments or placeholders that disclose the solution.

A private specification associates each proposal with its decision status, operation, target file, intended outcome, and level of intent abstraction. Target locators, such as text anchors, code symbols, cell coordinates, and interface elements, connect the editable content to the visual cues in the recording. Applying only the accepted changes yields the reference workspace, with unrelated content left unchanged.

Executable checks assess the requested artifact properties rather than requiring an exact match to the reference workspace. For structured data, they inspect parsed properties or query results; for protected content, they compare against the initial workspace. This allows different implementations of the same intended change.

\subsection{Discussion Generation}
\label{app:discussion_recording}

We turn the task specification into multi-speaker Chinese dialogue with domain-appropriate participant roles and conversational exchanges. Accepted proposals, rejections, withdrawals, and non-task utterances are interleaved, so that the agent must track how decisions develop over the meeting. Withdrawals include both an initial proposal and a subsequent retraction. Brief opening and closing exchanges frame the discussion without summarizing all decisions or repeating the target values.

Dialogue turns are annotated with speaker identities, discussion-item links, decision statuses, and pauses. These private annotations guide speech synthesis and the timing of visual cues. References to visual actions are restricted to those supported by the corresponding recording pipeline.

\subsection{Audio-Visual Cue Design}
\label{app:cue_assignment}

We separate what the dialogue conveys from what the agent must recover visually. Speech communicates the requested operation and new values, while visual cues identify the target. Visible identifiers, such as cell coordinates, text anchors, filenames, and timeline positions, are reserved for the visual channel rather than read aloud. The dialogue instead uses references such as \emph{this cell} or \emph{this part}, grounded in the corresponding visual cue.

For cross-file edits, speech identifies the source document and the relevant portion to consult, but the agent must retrieve the value or formula from that document. For temporal media edits, the visual cue identifies the interval, while speech specifies the operation and any new parameter that is not visible on screen.


\subsection{Synthetic Recording and Synchronization}
\label{app:rendering_speech}

Synthetic videos are rendered at $1280\times720$ pixels and 12 frames per second. A PIL-based renderer produces editor, table, preview, image, and logic views. Office and HTML artifacts are laid out with WeasyPrint and rasterized with PyMuPDF before composition. The cursor indicates where an edit should be made, while the dialogue conveys the requested change.

Speech is synthesized utterance by utterance as 24\,kHz MP3 audio, using voice-pool cloning or Seed-TTS 2.0 with a consistent voice assignment for each speaker. We use \texttt{gpt-5.5} for scenario, dialogue, and workspace generation, and \texttt{gemini-3.5-flash} for construction-time media inspection. Repair stages use \texttt{gpt-6-astra} and \texttt{gpt-5.5}.

The duration of each synthesized utterance determines its interval on a shared audio-video timeline. We insert a base gap of 0.5 seconds between utterances and 1.2 seconds for annotated long pauses, with additional pauses for speaker changes and non-task exchanges. Video frames and the assembled audio track use the same intervals, making synchronization part of the rendering process.

\subsection{Human Recording Protocol}
\label{app:human_recording}

\begin{figure}[t]
    \centering
    \includegraphics[width=\linewidth]{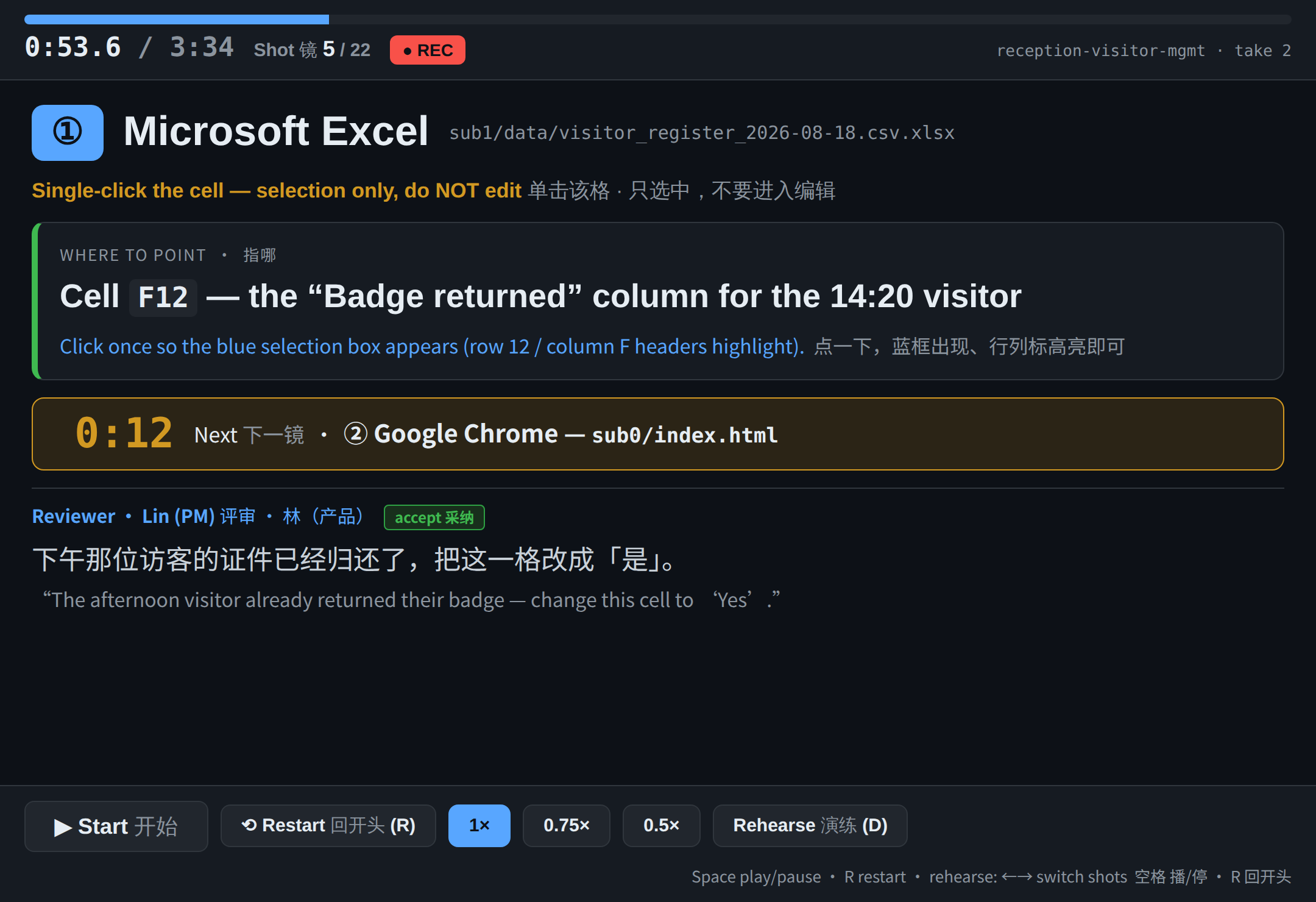}
    \caption{Operator-side recording console, shown in bilingual form. It provides the application window, target, visual action, dialogue, and segment timing. The console and its private annotations are excluded from the recording presented to the agent.}
    \label{fig:app_recording_console}
\end{figure}

\paragraph{Recording setup.}
Operators follow the scripted dialogue while interacting with real applications. Figure~\ref{fig:app_recording_console} shows the operator console on one display, which provides the application window, target, visual action, dialogue, and segment timing. Only the separate display containing the application windows is recorded, and dialogue is monitored through headphones. Application windows are maximized to retain file and interface context. Recordings are typically captured at widths of 1280--1920 pixels and scaled down toward 1280 pixels without upsampling.

\paragraph{Visual interactions.}
Each segment contains one action in one application window, allowing unsuccessful takes to be re-recorded independently. Operators may select cells or text, point to image regions, scroll, and play or pause media, but leave the workspace unchanged. Workspace files are marked read-only. During references such as \emph{here}, operators hold the native system cursor on the target; window changes occur at segment boundaries.

\paragraph{Assembly and alignment.}
In the primary browser-based workflow, paired start and end signals align each recorded segment with the dialogue. These offsets are cross-checked against the recording-page timestamps, with discrepancies above 150\,ms flagged for inspection. Segments are then trimmed and concatenated, and any captured audio is replaced with the clean synthesized dialogue track.

\paragraph{Target calibration and quality checks.}
Before recording, operators can calibrate image regions or media intervals to match the displayed targets. Corrections are propagated to the task specification, verifier, reference workspace, and gold instructions. Recording checks cover technical validity, cursor behavior, and visible task metadata. Pointer-placement and holding issues are flagged for inspection, while recordings exposing task identifiers are rejected. The script and operator console are excluded from the captured view.

\subsection{Validation and Information Separation}
\label{app:construction_validation}

The reference workspace must pass all checks, while the unchanged initial workspace must fail the required-change checks. Properties already satisfied in the initial workspace, such as preserved structure or an unchanged file inventory, are evaluated as preservation constraints rather than completed changes.

Additional checks assess target locators, the scope of reference changes, and the separation of spoken information from visual identifiers. The recording-alignment and execution audits in Section~\ref{sec:quality_control} assess whether the intended decisions are recoverable and executable. Agents receive the initial workspace and recording; private task specifications, reference workspaces, and verifier code are withheld.

\begingroup
\color{black}
\subsection{Human Baseline and Quality Checks}
\label{app:human_quality_checks}

\paragraph{Human baseline protocol.}
We invited 15 PhD students to participate in the human baseline, covering all 124 human-recorded tasks and 120 sampled synthetic tasks (approximately 10\% of the synthetic split). Participants received no gold instructions. They first watched the full meeting video without workspace access, then had 10 minutes to inspect and edit the workspace, with video revisits allowed during editing. At the deadline, they stopped editing; the workspace state at that point was scored for task success, E-Rate, and P-Rate using the same executable checks as the agents (Table~\ref{tab:main_result}).

\paragraph{Post-task quality assessment.}
After the task-performance study, the same participants assessed all these tasks using three criteria, complementing the construction-time validation in Section~\ref{app:construction_validation}:

\begin{enumerate}
    \item \textbf{Correctness (0/1).} Whether task requirements are clear and executable, visual references match the workspace, and reference edits and checks agree with the final decisions (1 = correct; 0 = a substantive issue).
    \item \textbf{Realism (0/1/2).} Whether the meeting is natural and contextually plausible in its dialogue, participant roles, decision dynamics, and audiovisual coordination, including checks for obvious generation-induced biases such as stereotyped roles or implausible interactions (2 = realistic; 1 = broadly realistic with minor issues; 0 = clearly unrealistic or substantially distorted).
    \item \textbf{Hallucination (0/1).} Whether the task contains unsupported content, such as references to nonexistent workspace objects or reference edits not supported by the discussion (0 = no hallucination identified; 1 = hallucination identified).
\end{enumerate}

\begin{table}[H]
    \centering
    \color{black}
    \small
    \setlength{\tabcolsep}{5pt}
    \renewcommand{\arraystretch}{1.08}
    \caption{\textcolor{black}{Human quality ratings (\%). Synthetic results use 120 sampled tasks (approximately 10\%).}}
    \label{tab:human_quality_checks}
    \begin{tabular*}{\linewidth}{@{\extracolsep{\fill}}llcc@{}}
        \toprule
        Criterion & Score & Human-recorded (124) & Synthetic (120) \\
        \midrule
        Correctness & 1 & 100.0 & 100.0 \\
                    & 0 & 0.0 & 0.0 \\
        \addlinespace[2pt]
        Realism     & 2 & 98.4 & 92.5 \\
                    & 1 & 1.6 & 7.5 \\
                    & 0 & 0.0 & 0.0 \\
        \addlinespace[2pt]
        Hallucination & 0 & 100.0 & 100.0 \\
                      & 1 & 0.0 & 0.0 \\
        \bottomrule
    \end{tabular*}
\end{table}

All audited tasks passed the correctness check, with no hallucinations identified and high realism ratings overall. These results support the correctness and internal consistency of the benchmark's tasks and reference outcomes.
\par
\endgroup

\section{Experimental Details}
\label{app:experimental_details}

\subsection{Standard Evaluation Protocol}
\label{app:standard_protocol}

Each task runs in a separate \texttt{e2b} sandbox containing the initial workspace and meeting recording. A shared prompt gives the working directory, file inventory, and recording path, and asks the agent to implement the team's final decisions. It does not reveal the accepted changes, target locations, or reference values.

As described in Section~\ref{sec:models_and_tools}, agents have up to 100 turns to inspect the available evidence, execute code, and modify files. Each generation is limited to 16{,}000 tokens. A run ends when the agent stops or reaches the turn limit. Agents are instructed to store intermediate media extracts outside the project directory to avoid unintended workspace changes.

\subsection{Workspace and Perception Tools}
\label{app:tools}

Table~\ref{tab:app_tools} summarizes the evaluation tools. Workspace operations run inside the sandbox, while media-perception requests are handled by the host.

\begin{table}[H]
    \centering
    \small
    \setlength{\tabcolsep}{4pt}
    \renewcommand{\arraystretch}{1.14}
    \caption{Workspace and media-perception tools in the evaluation
    environment.}
    \label{tab:app_tools}
    \begin{tabularx}{\linewidth}{@{}l
        >{\raggedright\arraybackslash}X@{}}
        \toprule
        Tool & Interface and behavior \\
        \midrule
        \texttt{Bash}
            & Executes a shell command; its timeout defaults to 300
              seconds and is capped at 600 seconds. \\
        \texttt{Edit}
            & Replaces an exact string in a file. A match must be
              unique unless replacement of all matches is requested. \\
        \texttt{Glob}
            & Finds files matching a path pattern. \\
        \texttt{Grep}
            & Searches file contents using a regular expression. \\
        \texttt{Read}
            & Returns numbered text-file lines, optionally restricted
              by an offset and line count. \\
        \texttt{Write}
            & Writes file contents, creating parent directories and
              replacing an existing file when necessary. \\
        \texttt{code}
            & Runs Python in a fresh process with the workspace as
              its working directory; files persist between calls. \\
        \texttt{read\_media}
            & Accepts a media path, directory, or glob and returns
              evidence according to the perceptual profile. \\
        \texttt{omni\_av\_tool}
            & Accepts a media path and a question and returns the
              auxiliary model's answer as text. \\
        \bottomrule
    \end{tabularx}
\end{table}

\subsection{Artifact Verification}
\label{app:verification}

Each task has an executable Python verifier; multi-subtask tasks aggregate their constituent verifiers. Scoring does not use an LLM judge. Required-change checks evaluate the requested artifact properties, and preservation checks compare protected content with the initial workspace. In particular, unrelated files are protected against byte-level modification.

We use the metrics defined in Section~\ref{sec:evaluation_metrics}. An accepted change or preservation constraint is satisfied only when all checks associated with it pass. \emph{Task success} requires all required-change and preservation checks to pass. \emph{E-Rate} and \emph{P-Rate} are computed per task and then averaged across tasks; P-Rate excludes tasks with no preservation constraints. This distinguishes completing some edits from delivering a fully correct workspace.

\subsection{Omni-CoWork Skill}
\label{app:omni_cowork_skill}

The following is the complete skill text used for Gemini and Seed in Section~\ref{sec:method}. We inject it directly into each agent's prompt, keeping tool access and resource budgets identical to the corresponding baseline. Its three steps cover final-decision recovery (\textsc{Intent}), artifact grounding (\textsc{Ground}), and edit verification (\textsc{Realize}).

\begin{apppromptbox}{Omni-CoWork Skill}
\noindent\texttt{\#\# How to work this task}

Three things decide success:
\begin{enumerate}
    \item INTENT --- the change to make lives in the recording's PICTURE (cursor / red dot showing which file / line / element) AND its AUDIO (the target value). Use both. Capture every decision that is the team's FINAL word; ignore anything overruled or withdrawn. Missing a requested change is the main way to fail, so be exhaustive.
    \item GROUND --- open the real files; pin each decision to an exact file, location, and new value. If you cannot pin it, look again --- do not guess.
    \item REALIZE --- make the edits on disk (not just in your reply), then re-check each one: right value, nothing missed, nothing unauthorized changed.
\end{enumerate}

Your output is the files themselves. Turns are limited --- keep moving.
\end{apppromptbox}

\begingroup
\color{black}
\subsection{Agent Refusals}
\label{app:agent_refusals}

We observed no refusals in the eight original agent configurations in Table~\ref{tab:main_result}, comprising seven model baselines and the gold-instruction reference. However, preliminary experiments with Opus-5 revealed refusals. We therefore evaluated Opus-5 on the full benchmark of 124 human-recorded tasks and 1{,}213 synthetic tasks. Table~\ref{tab:opus5_refusal_rates} reports the observed refusal rates.

\begin{table}[H]
    \centering
    \color{black}
    \small
    \setlength{\tabcolsep}{6pt}
    \renewcommand{\arraystretch}{1.08}
    \caption{\textcolor{black}{Opus-5 refusal rates on the full benchmark.}}
    \label{tab:opus5_refusal_rates}
    \begin{tabular*}{\linewidth}{@{\extracolsep{\fill}}lcc@{}}
        \toprule
        Split & Tasks & Refusal rate (\%) \\
        \midrule
        Human-recorded & 124 & 3.2 \\
        Synthetic & 1{,}213 & 15.9 \\
        \bottomrule
    \end{tabular*}
\end{table}

Repeated refusals occurred in the domains listed in Table~\ref{tab:opus5_refusal_domains}, alongside representative tasks.

\begin{table}[H]
    \centering
    \color{black}
    \small
    \setlength{\tabcolsep}{5pt}
    \renewcommand{\arraystretch}{1.12}
    \caption{\textcolor{black}{Domains with repeated Opus-5 refusals and representative tasks.}}
    \label{tab:opus5_refusal_domains}
    \begin{tabularx}{\linewidth}{@{}>{\raggedright\arraybackslash}p{0.28\linewidth}>{\raggedright\arraybackslash}X@{}}
        \toprule
        Domain & Representative task \\
        \midrule
        Healthcare & Revising charts in a day surgery center's weekly turnover report \\
        Manufacturing and industry & Revising minutes from an assembly-line balancing improvement review \\
        Finance, insurance, and accounting & Reviewing webpage animations for a bond underwriting roadshow \\
        Data communications & Revising slides for a review of an alert consolidation plan \\
        \bottomrule
    \end{tabularx}
\end{table}

We observed no refusals in the original evaluation, but Opus-5, a more capable model with stricter safety screening, did refuse tasks in domains that may be perceived as sensitive.
\par
\endgroup

\begingroup
\color{black}
\subsection{Failure-Mode Attribution}
\label{app:failure_attribution}

We analyze failed trajectories from the seven standard agents and the Opus 4.8 + Gold Instructions reference to distinguish errors in perception, localization, and execution from turn-budget exhaustion. We first manually inspected 50 failed tasks per configuration to develop the taxonomy in Table~\ref{tab:failure_taxonomy}. It contains four broad categories and 12 assignable labels: 11 subtypes within the first three categories, plus turn-budget exhaustion, which has no subtypes.

\begin{table}[H]
    \centering
    \color{black}
    \small
    \setlength{\tabcolsep}{4pt}
    \renewcommand{\arraystretch}{1.12}
    \caption{\textcolor{black}{Failure taxonomy. Perception covers decision recovery (D), localization covers object grounding (G), and execution covers editing and delivery (E). Turn-budget exhaustion is a separate category without subtypes.}}
    \label{tab:failure_taxonomy}
    \begin{tabularx}{\linewidth}{@{}>{\raggedright\arraybackslash}p{0.17\linewidth}>{\raggedright\arraybackslash}p{0.27\linewidth}>{\raggedright\arraybackslash}X@{}}
        \toprule
        Category & Subtype & Definition \\
        \midrule
        \textbf{Perception (D)} & D1 Audiovisual misreading & Misreads or mishears text, values, or discussion content. \\
        & D2 Decision omission & Fails to include an accepted decision. \\
        & D3 Decision-status confusion & Confuses acceptance, rejection, withdrawal, or the final version, and acts on a superseded decision. \\
        & D4 Task-logic error & Misunderstands the content, scope, constraints, or relationships among requirements. \\
        \midrule
        \textbf{Localization (G)} & G1 Incorrect target & Selects the wrong file, page, cell, region, or object. \\
        & G2 Reference-resolution error & Incorrectly resolves a cross-file pointer, alias, or indirect reference. \\
        & G3 Media-to-file mapping error & Incorrectly maps video time or screen coordinates to locations in the source file. \\
        \midrule
        \textbf{Execution (E)} & E1 Incorrect edit & Identifies the correct target but makes an incorrect formula, value, format, code, or media edit. \\
        & E2 Incomplete execution or delivery & Omits an operation or fails to save, export, or deliver the result. \\
        & E3 Preservation violation & Modifies protected content or unrelated objects. \\
        & E4 Step or state error & Uses an incorrect dependency order, or later operations overwrite earlier results. \\
        \midrule
        \textbf{Turn-budget exhaustion} & --- & Reaches the turn limit before completing the task. \\
        \bottomrule
    \end{tabularx}
\end{table}

\paragraph{Attribution procedure.}
We apply the following pipeline to failed trajectories: (1) GPT-6.1-sol compares the gold instructions with the actual execution trajectory to locate the first erroneous step and explain why it is incorrect; (2) it receives the trajectory segment surrounding that step, the explanation from Step~1, the gold instructions, and the final edited workspace, and assigns a failure label; (3) human annotators label cases that GPT-6.1-sol cannot classify. Each failed task receives one primary label.

\begin{table}[H]
    \centering
    \color{black}
    \fontsize{7}{8.4}\selectfont
    \setlength{\tabcolsep}{1.8pt}
    \renewcommand{\arraystretch}{1.0}
    \setlength{\aboverulesep}{1pt}
    \setlength{\belowrulesep}{1pt}
    \caption{\textcolor{black}{Failure attribution by category and subtype (\%), combining human-recorded and synthetic tasks. Bold overall and category rates use all 1{,}337 tasks as the denominator. Subtype percentages use the corresponding category for each agent as the denominator.}}
    \label{tab:failure_attribution}
    \begin{tabularx}{\linewidth}{@{}>{\raggedright\arraybackslash}p{0.34\linewidth}*{8}{>{\centering\arraybackslash}X}@{}}
        \toprule
        Failure category / subtype & \shortstack{Opus\\4.8} & \shortstack{DeepSeek\\V4 Pro} & \shortstack{Grok\\4.6} & \shortstack{Qwen3.7\\Max} & \shortstack{Kimi\\K3} & \shortstack{Gemini\\3.8 Flash} & \shortstack{Seed\\2.1 Pro} & \shortstack{Opus 4.8\\+ Gold} \\
        \midrule
        \textbf{Overall failure rate} & \textbf{82.4} & \textbf{83.2} & \textbf{84.4} & \textbf{92.6} & \textbf{91.0} & \textbf{77.6} & \textbf{80.6} & \textbf{42.8} \\
        \midrule
        \textbf{Perception (D)} & \textbf{28.6} & \textbf{28.9} & \textbf{23.6} & \textbf{30.1} & \textbf{18.8} & \textbf{21.6} & \textbf{23.3} & \textbf{7.2} \\
        \hspace{1em}D1 Audiovisual misreading & 2.7 & 4.5 & 7.2 & 1.6 & 5.0 & 3.0 & 5.0 & 0.0 \\
        \hspace{1em}D2 Decision omission & 34.9 & 40.1 & 36.0 & 42.8 & 51.8 & 48.3 & 40.8 & 56.3 \\
        \hspace{1em}D3 Decision-status confusion & 0.7 & 1.3 & 0.8 & 1.6 & 2.7 & 1.7 & 1.9 & 0.0 \\
        \hspace{1em}D4 Task-logic error & 61.8 & 54.1 & 56.0 & 54.0 & 40.5 & 47.0 & 52.3 & 43.8 \\
        \midrule
        \textbf{Localization (G)} & \textbf{22.4} & \textbf{20.7} & \textbf{13.6} & \textbf{26.0} & \textbf{13.3} & \textbf{23.8} & \textbf{13.3} & \textbf{6.5} \\
        \hspace{1em}G1 Incorrect target & 73.8 & 83.6 & 78.6 & 90.2 & 81.0 & 80.7 & 72.6 & 56.3 \\
        \hspace{1em}G2 Reference-resolution error & 16.8 & 10.5 & 9.3 & 7.1 & 7.5 & 7.6 & 13.7 & 43.7 \\
        \hspace{1em}G3 Media-to-file mapping error & 9.4 & 5.9 & 12.1 & 2.7 & 11.5 & 11.7 & 13.7 & 0.0 \\
        \midrule
        \textbf{Execution (E)} & \textbf{26.5} & \textbf{15.6} & \textbf{20.0} & \textbf{35.8} & \textbf{16.0} & \textbf{19.3} & \textbf{20.7} & \textbf{29.1} \\
        \hspace{1em}E1 Incorrect edit & 40.1 & 57.0 & 76.1 & 27.7 & 61.7 & 59.8 & 63.5 & 68.9 \\
        \hspace{1em}E2 Incomplete execution or delivery & 54.3 & 24.5 & 9.3 & 61.6 & 20.6 & 27.0 & 15.9 & 12.0 \\
        \hspace{1em}E3 Preservation violation & 5.4 & 18.2 & 13.4 & 10.2 & 17.3 & 13.2 & 20.2 & 18.7 \\
        \hspace{1em}E4 Step or state error & 0.3 & 0.3 & 1.1 & 0.5 & 0.5 & 0.0 & 0.4 & 0.4 \\
        \midrule
        \textbf{Turn-budget exhaustion} & \textbf{5.0} & \textbf{18.0} & \textbf{27.1} & \textbf{0.7} & \textbf{42.9} & \textbf{12.9} & \textbf{23.2} & \textbf{0.0} \\
        \bottomrule
    \end{tabularx}
    \par\smallskip
    \begin{minipage}{\linewidth}
    \fontsize{7}{8.4}\selectfont
    Subtype percentages retain the existing attribution labels, including inferred assignments. Subtype definitions appear in Table~\ref{tab:failure_taxonomy}; sums may differ slightly from 100\% due to rounding.
    \end{minipage}
\end{table}

\paragraph{Findings.}
Perception is the largest pooled failure category across the seven standard agents, accounting for 29.6\% of failed runs. The mean perception-error rate is 22.5\% of all tasks for the two Omni agents, compared with 26.0\% for the five LLM-based agents. Failures also differ across models: localization dominates for Gemini, execution for Qwen, and budget exhaustion for Kimi and Grok. Among Kimi's budget-exhaustion failures, 66.9\% repeatedly call the perception model until the budget runs out, suggesting that perception difficulties can also manifest as prolonged tool-use loops. For Opus, gold instructions reduce perception errors from 28.6\% to 7.2\% and localization errors from 22.4\% to 6.5\% of all tasks. Execution then accounts for 68.0\% of its remaining failures. Because attribution uses the first error, this change in failure composition does not imply that gold instructions impair execution.
\par
\endgroup

\begingroup
\color{black}
\subsection{Omni-CoWork Skill Ablations}
\label{app:skill_ablation}

To examine the contribution of each component, we evaluate Gemini 3.8 Flash and Seed 2.1 Pro after individually removing \textsc{Intent}, \textsc{Ground}, or \textsc{Realize} from the full skill. Table~\ref{tab:skill_ablation} compares each ablation with the full skill.

\begin{table}[H]
    \centering
    \color{black}
    \small
    \setlength{\tabcolsep}{4pt}
    \renewcommand{\arraystretch}{1.08}
    \caption{\textcolor{black}{Omni-CoWork skill component ablations. Values are task success rates (\%). Each ablation removes one component from the full skill.}}
    \label{tab:skill_ablation}
    \begin{tabular*}{\linewidth}{@{\extracolsep{\fill}}lrrrr@{}}
        \toprule
        Prompt configuration & \multicolumn{2}{c}{Gemini 3.8 Flash} & \multicolumn{2}{c}{Seed 2.1 Pro} \\
        \cmidrule(lr){2-3}\cmidrule(lr){4-5}
        & Human-recorded & Synthetic & Human-recorded & Synthetic \\
        \midrule
        \textbf{Full Omni-CoWork skill} & \textbf{8.1} & \textbf{27.9} & \textbf{3.2} & \textbf{23.7} \\
        Without \textsc{Intent} & 2.4 & 20.8 & 1.6 & 20.5 \\
        Without \textsc{Ground} & 2.4 & 21.4 & 2.4 & 21.2 \\
        Without \textsc{Realize} & 3.2 & 22.6 & 1.6 & 20.2 \\
        \bottomrule
    \end{tabular*}
\end{table}

Removing any component lowers task success for both models on both splits relative to the full skill. For Gemini, removing \textsc{Intent} causes the largest drop on synthetic tasks (7.1 percentage points) and ties with \textsc{Ground} for the largest drop on human-recorded tasks (5.7 points). For Seed, removing \textsc{Realize} causes the largest drop on synthetic tasks (3.5 points) and ties with \textsc{Intent} for the largest drop on human-recorded tasks (1.6 points). These results support combining decision recovery, artifact grounding, and edit verification, while showing that their relative contributions vary across models.
\par
\endgroup

\begingroup
\color{black}
\subsection{Two-Agent System Implementation}
\label{app:two_agent_implementation}

We extend the Omni-CoWork skill in Appendix~\ref{app:omni_cowork_skill} into two complementary roles. Gemini 3.8 Flash performs an expanded \textsc{Intent} stage, combining iterative perception with work-order construction. The executor receives its instructions and retains the original \textsc{Ground} and \textsc{Realize} steps verbatim. The two role-specific skill prompts are given below.

\paragraph{Perception tools.}
The Omni agent uses three tools. \texttt{read\_media} provides standard audiovisual perception by placing multimedia content directly in the agent's context, as in Section~\ref{sec:models_and_tools}. \texttt{hifps} supplies video frames sampled at a higher frame rate as image inputs to capture rapid actions and brief visual changes. \texttt{verify} replays the relevant video with the existing perceptual results as context, allowing the agent to check and correct its interpretation against the recording.

\begin{apppromptbox}[colupper=black,coltitle=black,label=app:two_agent_perception_prompt]{Two-Agent Omni-CoWork: Perception Agent}
\noindent\texttt{\#\# How to perceive and recover intent}

Recover the team's final intent from the meeting and workspace, and give the execution agent precise instructions.

\begin{enumerate}
    \setlength{\itemsep}{3pt}
    \item PERCEIVE --- inspect the full meeting in chronological segments, combining speech, visual cues, and relevant workspace files. Capture speakers, screen changes, pointing, text, and values; use targeted replay to resolve uncertainty.
    \item UPDATE --- after each segment, update a cumulative summary linking earlier and later evidence. Track accepted, rejected, and withdrawn proposals, revising earlier interpretations to retain the team's final decisions.
    \item INSTRUCT --- produce a numbered work order covering every final accepted change. Specify the target file and location, exact operation and desired value or outcome, preservation constraints, dependencies, and supporting timestamps. Include rich audiovisual evidence, but make the intended edits explicit. Flag unresolved questions rather than guessing.
    \item FOLLOW UP --- when the executor asks for clarification or encounters a problem, revisit the relevant evidence and workspace, then return a focused answer and any necessary correction to the work order.
\end{enumerate}
\end{apppromptbox}

\begin{apppromptbox}[colupper=black,coltitle=black,label=app:two_agent_execution_prompt]{Two-Agent Omni-CoWork: Execution Agent}
\noindent\texttt{\#\# How to work this task}

Three things decide success:
\begin{enumerate}
    \item INTENT --- you will receive execution instructions from the Omni perception agent. Use its work order to track every requested change. If an instruction is unclear, conflicts with the actual workspace, or raises a question during execution, ask the Omni agent for targeted clarification. Provide the relevant file, location, and problem so it can revisit the evidence. Incorporate its answer before proceeding with the affected edit; do not guess.
    \item GROUND --- open the real files; pin each decision to an exact file, location, and new value. If you cannot pin it, look again --- do not guess.
    \item REALIZE --- make the edits on disk (not just in your reply), then re-check each one: right value, nothing missed, nothing unauthorized changed.
\end{enumerate}

Your output is the files themselves. Turns are limited --- keep moving.
\end{apppromptbox}
\par
\endgroup

\section{Prompt Templates}
\label{app:prompts}

\subsection{Standard Evaluation Prompts}
\label{app:evaluation_prompts}

The standard edit-mode system prompt combines a common instruction with an LLM- or Omni-specific capability block. Both model types receive the same initial user-message template. These templates describe the standard evaluation; the diagnostic protocols in Section~\ref{sec:further_analysis} explicitly modify the available evidence or interaction rules.

\begin{apppromptbox}{Common System Instruction}
You are working inside a sandbox on a small project. Use the tools
you are given. Be precise: change only what you were asked to
change, and leave everything else exactly as it is.
\end{apppromptbox}

\begin{apppromptbox}{LLM Capability Block}
\noindent\texttt{\#\# Your senses in this run}
\begin{itemize}
    \setlength{\itemsep}{2pt}
    \item You CANNOT see the recording, and there is no route to
        its picture in this run.
    \item You CANNOT hear. You have no ability to process audio at
        all. 
    \item The recording is a real file in this run (the message
        tells you where). Reading its bytes with code tells you
        nothing about what is in it; your tools do:
        \begin{itemize}
            \setlength{\itemsep}{2pt}
            \item \texttt{omni\_av\_tool} answers a question about
                it, as text.
        \end{itemize}
        Use them freely --- a call costs you nothing but a turn.
    \item Keep anything you extract outside the project directory
        (e.g. under \texttt{/tmp}); the project files are the only
        thing you should be editing.
\end{itemize}
\end{apppromptbox}

\begin{apppromptbox}{Omni Capability Block}
\noindent\texttt{\#\# Your senses in this run}
\begin{itemize}
    \setlength{\itemsep}{2pt}
    \item You CAN see: pictures of the recording can be put into
        your context, and you perceive them yourself --- but none
        are there yet; you have to go get them.
    \item You CAN hear: the audio can be put into your context and you perceive it yourself — but none is there yet; you have to go get it.
    \item The recording is a real file in this run (the message
        tells you where). Reading its bytes with code tells you
        nothing about what is in it; your tools do:
        \begin{itemize}
            \setlength{\itemsep}{2pt}
            \item \texttt{read\_media} puts the video itself into
                your own context, so you perceive it.
            \item \texttt{omni\_av\_tool} answers a question about
                it, as text.
        \end{itemize}
        Use them freely --- a call costs you nothing but a turn.
    \item Keep anything you extract outside the project directory
        (e.g. under \texttt{/tmp}); the project files are the only
        thing you should be editing.
\end{itemize}
\end{apppromptbox}

\begin{apppromptbox}{Initial User Message}
Your working directory is \texttt{\{workdir\}} and has these files:
\texttt{\{files\}}. The meeting recording is a file at
\texttt{\{recording\_path\}} --- use your tools to read it. Based on
what the team asks for in the meeting, edit the files in place
(read a file, then write the modified file back). Change only what
the team decides to change and leave everything else exactly as it
is. When you are done, stop --- you do not need to print the files.
\end{apppromptbox}

\subsection{Selected Construction Prompts}
\label{app:construction_prompts}

The following blocks present selected construction-prompt excerpts in English. Template variables are filled with task-specific values during construction; the dialogue-generation prompt requests Chinese dialogue.

\begin{apppromptbox}[label=app:prompt_concept]{Concept Design}
\textbf{System prompt.}\par
You are a senior benchmark editor. Produce diverse, realistic, and verifiable task concepts. Output only a strict JSON array, without explanations or Markdown fences.

\medskip
\textbf{Task-template excerpt.}\par 
Design a batch of \texttt{\{n\}} concepts for \texttt{\{label\}} tasks in Omni-CoWork. Each task will provide a workspace containing real files and distractors, together with a multi-person review recording in which participants discuss and point to the requested changes. The evaluated model will edit the workspace based on the recording, and the result will be checked by code for both required changes and preservation.

Output a strict JSON array. Each concept specifies an identifier, artifact family, mode, concrete professional domain, brief, file inventory, and a sketch of discussion items. The brief describes the files and the kind of changes under discussion in one or two sentences, without revealing specific values or answers.

Use distinct domains across the batch and cover multiple file types. Mix direct requirements, symptoms, and commentary, using the L1, L2, and L3 abstraction labels. Each discussion sketch must contain at least two accepted proposals, one rejected proposal, one withdrawn proposal, and one non-task item. A withdrawal must represent a genuine change of mind.

Do not reveal answers in the brief or file descriptions. Store the final intended changes only in the private intent field.
\end{apppromptbox}

\begin{apppromptbox}[label=app:prompt_materialize]{Workspace and Verifier Materialization}
\textbf{System prompt.}\par
You are a senior benchmark task engineer. Output only a strict JSON object, without explanations or Markdown code fences.

\medskip
\textbf{Task-template excerpt.}\par
Instantiate the supplied task concept as an executable task. The meeting recording itself is the instruction: the evaluated model must infer the final decisions, locate the corresponding files, apply the accepted changes, and deliver the workspace. Scoring must use code to verify both that required changes were made and that protected content was preserved.

Return the initial workspace files, discussion items, reference files after accepted changes, and verifier source. Initial files must be realistic, self-consistent, and neutral, without comments, TODOs, or placeholders that hint at the requested answer. Include at least one distractor file.

Only accepted proposals may alter the reference files. Relative to the initial workspace, change only accepted targets while preserving unrelated content and required structure. When a format requires reserialization or re-encoding, verify preservation of the relevant content and properties rather than byte identity. Provide target locators grounded in the actual initial contents.

At least 60\% of accepted targets must lie within a naturally occurring group of at least three similar items, so that visual pointing determines which item is meant. Do not insert artificial duplicates merely to create ambiguity.

Make verification implementation-independent. For data operations, parse files and check properties or result sets rather than exact reference text. A required-change check must fail on the initial workspace and pass on a correct result. Properties that already hold in the initial workspace, including preserved structure and file inventory, are preservation checks, not required changes. Preservation checks compare the output with the initial workspace.
\end{apppromptbox}

\begin{apppromptbox}[label=app:prompt_split]{Allocation Between Speech and Visual Evidence}
\textbf{System prompt.}\par
You are an information-channel auditor for evaluation data. Output only strict JSON, without explanations or Markdown fences.

\medskip
\textbf{Task-template excerpt.}\par
The following is the private specification of a task in which a video serves as the instruction. Cursor pointing conveys where or which items to change, while dialogue conveys what to change them to. Split each requested modification into these two parts for dialogue generation.

For each item, produce \texttt{say}: the values or effects that must be spoken to specify the intended change; and \texttt{show\_only}: target-identifying information conveyed by the cursor and visual display rather than read aloud. This includes pointed-to item names, visible anchors, timeline positions, cell coordinates, and target filenames or paths. Dialogue must refer to these targets deictically.

Apply \texttt{show\_only} to information used to identify the target, not to all text visible on screen. New values that cannot be recovered from the visual evidence or a specified source document must be placed in \texttt{say}. Do not exclude a required spoken value merely because the same string appears elsewhere on screen.

For cross-document requirements, the source document and the relevant portion to consult must be expressible in \texttt{say}. Do not speak the source value or formula itself: the agent must open the source document to retrieve it.

For audio or video modifications, the visual timeline conveys the interval, while speech must state the action, such as trimming, concatenating, speeding up, slowing down, or muting, together with any new parameter that cannot be read from the screen. A selected interval without an action is insufficient.

The same separation applies to rejected and withdrawn proposals. Output a JSON object whose \texttt{splits} list contains an item identifier, \texttt{say}, and \texttt{show\_only} for each item.
\end{apppromptbox}

\begin{apppromptbox}[label=app:prompt_dialogue]{Discussion Generation}
\textbf{System prompt.}\par
You are an experienced recorder of product and engineering review meetings. Output only strict JSON, without explanations or Markdown fences.

\medskip
\textbf{Task-template excerpt.}\par
The following is private construction information for an Omni-CoWork task. A team is reviewing files in a workspace and discussing whether to change the indicated content. Turn the specified decisions into a natural multi-person review dialogue.

Use exactly \texttt{\{n\_speakers\}} speakers with roles appropriate to the domain. Write natural, conversational Chinese with short utterances, exchanges, interruptions, agreement, and self-correction. Represent pauses through annotations rather than stage directions that would be read aloud.

Include one or two opening utterances introducing the review without announcing the number or details of the changes. Include one or two closing utterances without listing the decisions or repeating target values.

Do not assign one utterance mechanically to every item. Accepted proposals may develop through several exchanges. Interleave decisions rather than grouping all accepted proposals before rejections and withdrawals. At least one rejection or withdrawal must occur between two accepted proposals.

For an accepted proposal, preserve its assigned level of intent abstraction: a direct request, a description of a problem, or commentary implying an edit. Do not turn every proposal into an explicit instruction or provide code or implementation steps. Make final acceptance clear from the spoken exchange, without requiring a formulaic confirmation for every item. State any new value that cannot be recovered from the visual evidence or workspace. For a rejected proposal, make clear that the proposed change will not be applied. A withdrawn proposal requires an initial proposal and a later explicit withdrawal. Non-task dialogue must not introduce an editing requirement.

Never read aloud the target identifiers reserved for visual evidence. Use references such as ``this part'' or ``the item the cursor points to.'' Match the reference to the artifact type. Mention only visual actions that the recording actually shows; do not claim a zoom, highlight, or annotation that the renderer does not perform.

Return strict JSON containing the speaker list and dialogue turns. Each turn specifies the speaker, spoken Chinese text, associated item identifier when applicable, a turn-status annotation, and an
optional pause.
\end{apppromptbox}

\section{Future Work}
\paragraph{More effective methods.}
The Omni-CoWork skill improves task success, but performance remains far from the reliability required for practical deployment, motivating more effective methods for grounded collective reasoning. Promising directions include maintaining structured representations of accepted decisions and preservation constraints, linking each decision to supporting discussion evidence and concrete artifact locations, and updating these links as execution changes the workspace. Verification should distinguish missing changes from incorrect implementations and changes to files not mentioned, and use detected discrepancies to guide further perception and correction. The current skill encourages these behaviors through instructions; it does not establish that agents can carry them out reliably. Comparisons should control tool access and resource budgets to distinguish better grounding from additional computation.

\paragraph{Broader task scope.}
Future work can also extend the benchmark to more diverse scenarios, larger and more heterogeneous file systems, and richer operations, including artifact creation, reorganization, and coordinated cross-application updates. Longer collaborations would further require handling revised decisions, cross-file dependencies, and concurrent human edits, broadening the study of sustained alignment between collective intent and workspace changes.

\end{document}